# One Nervous System, Two Bodies: A Controlled Comparison of Inertial and Oscillatory Motion Kernels in Neurodynamics-Inspired Adaptive-Drift Swarm Optimization

Xu He, *Graduate Student Member, IEEE*, Xiaolin Meng, Youdong Zhang, *Graduate Student Member, IEEE*, Wenxuan Yin, *Graduate Student Member, IEEE*, Fengyuan Liu, Yuqing Ma, Xiangdong An, Jingnan Liu

***Abstract*—Nature-inspired metaheuristics are widely criticized as nominal innovations that add new names but limited testable content. Whether neurodynamics can contribute beyond metaphor remains open, and this paper answers in the affirmative at three levels. In approach, the leaky-integrate-and-fire (LIF) and threshold reset mechanism of spike-frequency adaptation (SFA) is turned into stagnation accumulation and threshold escape in optimization. The resulting slow adaptation channel is mounted on the inertial kernel of particle swarm optimization (PSO) and the oscillatory kernel of the sine cosine algorithm (SCA), written as different-order special cases of one master equation so that kernel dynamical order becomes the controlled variable. All claims are tested through previously proposed falsifiable predictions. On the CEC2022 benchmark, the two new algorithms deliver direct performance gains from the injected mechanisms, while kernel order determines the distribution shape of the channel's value and its optimal rhythm. Opposite trends between the two kernels, and a single dimension-amplified counterexample to the insensitivity claim, are registered as a partial falsification. All seven quantitative predictions hold in instrumented runs, upgrading the borrowing of neurodynamics from analogy to tested mechanistic correspondence. In spirit, this work offers a replicable route that borrows mechanisms with explicit mathematical form, isolates variables through controlled pairs, and openly registers negative results, turning whether inspiration provides testable content from a slogan into an operational design requirement. GitHub link: https://github.com/BINUCOE/Neurodynamic_Swarm_Optimization.**

## I. INTRODUCTION

THE swarm intelligence and evolutionary computation community has produced a vast number of new algorithms over the past two decades, many named after natural phenomena or biological behaviors, and their practical value and design quality have lately drawn systematic criticism [1]. Sörensen et al. [2] note that many metaphor-named algorithms are mathematically equivalent to existing ones, the new terminology hiding the fact. Camacho-Villalón et al. [3] reach a similar conclusion from a case-by-case examination of popular animal-metaphor algorithms: their novelty lies mainly in naming rather than mechanism. Vermetten et al. [4] add large-scale empirical evidence from 294 algorithm implementations: many metaphor-based algorithms do not outperform random search on standard benchmarks. These criticisms target not the act of drawing inspiration from nature itself, but nominal innovation that lacks design principles and testable content. This paper shares the judgment and attempts a different practice.

Our practice is to borrow from neuroscience a mechanism with explicit mathematical form and to subject every claim brought by the borrowing to experimental test. Two reasons make this borrowing workable.

First, the mechanism addresses the right problem. Premature convergence in optimization [5] and neural adaptation in neuroscience are, in abstract structure, one phenomenon: a system slowly stops responding to input that persists unchanged. The nervous system solves it with spike-frequency adaptation (SFA), whose mathematical form, leaky integrate-and-fire (LIF) plus threshold reset [6], translates directly into stagnation accumulation and threshold escape in optimization. Such mechanisms are systematically studied in continuous attractor neural networks (CANN), where slow adaptation destabilizes the stationary bump and enables anticipative tracking of moving inputs [7].

Second, the mechanism is testable. Written as differential equations, it yields quantitative predictions, for instance a mean inter-trigger interval equal to the product of the time constant and the threshold. These predictions can be confirmed or refuted experimentally, not left at the level of metaphor.

In addition, the pursuit of a minimal kernel leads to a serendipitous finding. Simplifying the update equations of particle swarm optimization (PSO) [8] yields a structurally minimal oscillatory algorithm, which in hindsight proves nearly identical to the published sine cosine algorithm (SCA) [9], the two differing only in the order of the equation of motion. This provides a natural setting for loading the same mechanism into two kernels of different orders.

This work was supported by the Natural Science Foundation of Jiangsu Province under Grant No. BK20243064. Xu He receives support from the Postgraduate Research & Practice Innovation Program of Jiangsu Province under Grant No. SJCX24_0067 and SEU Innovation Capability Enhancement Plan for Doctoral Students under Grant No. CXJH_SEU 24204.

(*Corresponding author: Xiaolin Meng*)

Jingnan Liu is with the Research Center of Satellite Navigation and Positioning Technology, Wuhan University, Wuhan, China.

All other authors are with the School of Instrument Science and Engineering, the China-UK Research Centre on Intelligent Mobility, State Key Laboratory of Comprehensive PNT Network and Equipment Technology, Southeast University, Nanjing 210096, China (e-mail: xiaolin_meng@seu.edu.cn).

Xiaolin Meng is also with the Faculty of Engineering, Imperial College London, London SW7 2AZ, UK.

Color versions of one or more of the figures in this article are available online at http://ieeexplore.ieee.org

The overarching question of this work is whether neurodynamics can make a positive contribution to metaheuristic optimization beyond the metaphorical level, and if so, in what respects? An operational concrete question follows: when the same slow adaptation mechanism is transferred from an inertial motion kernel to an oscillatory motion kernel, will its role be preserved, altered, or reversed?

To answer it, this paper constructs a pair of controlled neurodynamics-inspired algorithms: PSO and SCA are written as different-order special cases of one master equation in neural mass model form [10], [11], onto whose two kernels the same slow adaptation channel is loaded with parameters identical item by item. The resulting algorithms (AD-PSO and AD-SCA) share the channel and all peripheral components, leaving the dynamical order of the kernel as the only controlled variable at the algorithm level, a structure dubbed “one body, two embodiments”. Notably, the pair was not reverse-assembled for comparison: the two algorithms were designed independently and only later found to constitute a controlled pair (Section V).

The paper then answers the question at three levels. (1) At the level of kernel dynamics, closed-form stability analyses of both kernels yield two law-level predictions (kernel dependence of channel value, and reversal of the optimal scheduling law) together with seven quantitative predictions. (2) At the algorithm level, a full evaluation on the CEC2022 benchmark [12], with mechanism ablation and channel-period dose-response experiments, tests the two law-level predictions. (3) At the level of the borrowing paradigm, the seven quantitative predictions are verified one by one in instrumented experiments, that is, runs with complete logging of internal states, over the full benchmark, with negative results and falsified hypotheses registered. All three answers are affirmative:

(1) The mechanism transfers: its injection brings statistically significant performance gains in both embodiments. Five algorithms enter the comparison: the proposed AD-PSO and AD-SCA, and three baselines, standard PSO, its variant with linearly decreasing inertia weight, and native SCA. AD-PSO achieves the best average rank across all test functions (1.208), and in pairwise Wilcoxon signed-rank tests, which compare two algorithms function by function and record a win, a tie, or a loss on each, it beats the two PSO baselines with a combined record of 42 wins, 4 ties, and 2 losses over the two dimensions. The gain is even more pronounced on the oscillatory-kernel side: AD-SCA defeats native SCA on 10 of the 12 functions at $D=10$ and 11 of 12 at $D=20$ (the rest tied), raising the SCA line from the bottom to the middle performance tier, where it no longer differs significantly from the PSO family.

(2) Channel value depends on the kernel. Removing the slow channel across all 24 datasets (12 functions×2 dimensions) raises the AD-SCA median error by 0.90 orders of magnitude, with significant degradation on 22 datasets (F3 by 9 to 10 orders). The same operation on the AD-PSO side is near-zero on median, with a single catastrophic +6.9 effect, a log-scale change in error, at F11 ($D=20$) only, registered as a partial falsification in Section IV-B.

(3) The optimal rhythm varies with kernel order and points in opposite directions: quickening the rhythm significantly harms AD-PSO (13 of 24 datasets) while slowing it harms AD-SCA (12 of 24 datasets), each kernel being harmed precisely by the rhythm preferred by the other.

The goal is controlled attribution, not new benchmark records. The contributions are fourfold.

(1) A design route: a neurodynamics-inspired practice that translates the CANN mechanism of slow adaptation destabilizing the bump into stagnation accumulation and threshold escape in optimization, and verifies the translation through falsifiable predictions.

(2) A unified framework: a neural-mass-style master equation casting the inertial and oscillatory kernels as order special cases, with closed-form stability analyses of both kernels that reveal, to the best of our knowledge, a previously unreported property of the standard SCA kernel, namely structural divergence and the absence of an intrinsic attracting sink.

(3) An empirical law: the value of the slow channel and the optimal scheduling law are governed by the kernel dynamical order, the two kernels preferring opposite directions.

(4) An attribution paradigm: a dual-algorithm controlled-comparison protocol backed by a single implementation source (all variants generated from one parameterized implementation by switch combinations), mechanism-by-mechanism ablation records, and open registration of falsified hypotheses and protocol revisions.

*Outline.* Section II reviews related work. Section III develops the methodology from the unified master equation to the two kernel embodiments, the neural mechanism, and the controlled pair. Section IV reports the results, Section V discusses the findings together with negative results and limitations, and Section VI concludes the paper.

# II. RELATED WORK

The criticism of existing work [2]-[4] offers a screening criterion for our literature survey: metaphorical naming by itself does not constitute a contribution, and borrowed inspiration must yield testable content [13], [14]. Following this criterion, this section organizes the literature along two lines directly relevant to this paper: Section II-A reviews the development of PSO and SCA, and Section II-B reviews the paths of neurodynamics into optimization and the related theoretical source.

## *A. Development of PSO and SCA*

The update rule of PSO consists of a velocity memory term and a stochastic stiffness attraction term, and the analysis of its particle dynamics has a long tradition: the deterministic contraction model of Clerc and Kennedy [15], the stability region under a simplified model derived by Trelea [16], the stagnation characterization of van den Bergh et al. [5], and the stochastic stability analysis of Kadirkamanathan et al. [17] established that kernel dynamics can be captured in closed or semi-closed form and, in turn, constrain parameter selection. These classic analyses, however, target a single kernel and serve mainly for parameter selection. This paper extends the tradition to a controlled comparison of two kernels, letting kernel analysis yield testable cross-kernel predictions before any experiment (Section III-B).

Enhancement works on PSO fall clearly into two categories in relation to the kernel. Peripheral enhancement leaves the update equations untouched and modifies only the information structure, parameter scheduling, or learning strategy, as in systematic comparisons of neighborhood topologies [18], linearly decreasing inertia weight [19], adaptive parameter control [20], comprehensive learning [21], and orthogonal learning [22]. The momentum continues, with two recent surveys [23], [24] reviewing the progress since 2018 and new variants still emerging, such as a dynamic-strategy-based DE-PSO hybrid [25] and a social learning PSO optimizer, whose stability is theoretically guaranteed [26]. Kernel-level modifications are remarkably rare: the constriction coefficient [15] is a parametric constraint rather than a structural change. Two generic components drawn from natural observations, Lévy flight [27] and niching [28], are usually injected into various algorithms as generic tricks. Our kick-out mechanism is motivationally adjacent to the former, both being threshold-triggered escape events, but deliberately differs in scale semantics, using a fixed magnitude rather than heavy-tailed steps (Section III-C); the niching idea appears here as a ring-topology neighborhood.

The update rule of SCA consists of multiplicative sine or cosine forcing and a linearly annealed gain. Improvement work around SCA is considerable, with more than 210 related papers between 2016 and 2021 [29], and the momentum continues: recent variants include TTOSCA [30], an SCA embedding Lévy flight and hybridized with population-based incremental learning [31], and a chaotic chimp–sine cosine hybrid [32]. The systematic correction of SCA’s origin-dependence bias [33] goes further, pointing to a design flaw in the update rule itself, and representative directions also include opposition-based learning [34], crossover operators [35], and multi-strategy hybridization [36].

Compared with the PSO side, two differences stand out. First, the improvements likewise concentrate on parameter tuning and operator stacking, while attempts to rebuild the kernel are absent. Second, to the best of our knowledge, the dynamical properties of the SCA kernel itself have received no theoretical analysis: whether the update rule converges, and if so in what manner, without relying on the exogenous annealing of the gain remains unanswered in the literature. This gap makes building an a priori stable correction for the oscillatory kernel an open problem, answered in closed form in Section III-B.

### *B. Paths of Neurodynamics into Optimization*

The combination of neurodynamics and optimization has followed two paths. The first uses dynamics as a solver: Hopfield et al. [37] mapped combinatorial optimization onto network energy functions and obtained approximate solutions through relaxation, after which recurrent neural network optimization developed into an independent direction. Here neurodynamics is the vehicle of solving, a paradigm apart from metaheuristic design. The second uses neural concepts as design inspiration, a recent representative being the Neural Population Dynamics (NPD) optimizer [38], which organizes the search around attractor approaching, coupling perturbation, and information projection and achieves competitive benchmark performance. The difference lies in the depth of the borrowing: NPD uses neurodynamic concepts to organize search strategies, whereas this paper requires every borrowed concept to correspond to testable quantitative predictions.

The path of this paper differs from both: it borrows a specific mechanism with explicit mathematical form and requires that every claim brought by the borrowing be testable. The borrowed mechanism rests on a complete theoretical foundation in CANN neurodynamics, from the analytically tractable model of Wu et al. [39], through the proof that SFA destabilizes the static bump and enables anticipative tracking of moving inputs [7], to a unified single-neuron model of slow adaptation [6]. In form, our master equation belongs to the neural mass model family, which developed from population averaging models [10] to cortical column models [11] and is the standard tool for describing the average dynamics of cortical populations.

In summary, the first path uses dynamics to solve optimization problems, and the second uses dynamics metaphors to name algorithms. This paper, inspired by neurodynamics modeling, proposes algorithm design hypotheses that can be falsified. The two lines converge here, and the gaps on both sides are one and the same: no work has placed the PSO and SCA kernels, whose components are highly similar and whose essential difference lies in the form of the motion term, within a single dynamical framework for controlled comparison; nor has any work borrowed the explicit mathematical form of slow adaptation destabilizing the static bump and produced testable quantitative predictions. A framework that loads a testable neural mechanism onto an analyzable motion kernel and examines their interaction under controlled conditions is still missing (Section III).

## III. METHODOLOGY

This section proceeds in the order of the body, the two embodiments, the neural mechanism, and the instantiation of the controlled pair: Section III-A unifies the two kernels under one master equation, Section III-B analyzes the stability of each kernel and proposes two law-level predictions, Section III-C defines the slow adaptation channel and shared peripheral components, and Section III-D instantiates AD-PSO and AD-SCA and audits the definition deviations of the controlled pair.

A thread running through this section is the fast-slow decomposition. Eq. 1 describes the fast subsystem, namely the motion kernel, and Eq. 6 the slow subsystem, namely the adaptation channel. The two are coupled through two interfaces: the improvement and stagnation events output by the kernel at each generation gate the accumulation and leakage of the slow channel (slow←fast), and when the channel variable crosses its threshold, a kick displacement is injected into the kernel (fast←slow). The neural mechanism is thus not a term in the equation of motion, but a slow controller wrapped around the kernel, which also underlies the control-theoretic reading in Section V-A.

### *A. The Body: Unified Master Equation*

The two algorithms can be written as instances of one stochastic dynamical system in different parameter regimes. As the fast subsystem, the motion kernel in continuous form reads:

$$mx'' + \gamma x' = -\nabla\Phi(x, x^*) + F_{\text{osc}}(x, x^*, t) + \xi_{kick}(t) + \eta(t) \tag{1}$$

Table I gives the symbol values under the two kernels. The master equation formally borrows the notation of the neural mass model family [10], [11], which characterizes population-averaged dynamics with differential equations; this paper claims only a formal correspondence, not a model of any specific neural structure. The slow adaptation variable does not appear in Eq. 1: it is defined in Section II-C and enters the fast subsystem through $\xi_{kick}$.

Upon discretization, the branch $m = 1$ gives the second-order inertial kernel:

$$\begin{gathered} v_{t+1} = w\,v_t + c_1 r_1\,(pb - x_t) + c_2 r_2\,(l_{best} - x_t) \\ x_{t+1} = x_t + v_{t+1} \end{gathered} \tag{2}$$

TABLE I
MEANING OF THE SYMBOLS IN THE UNIFIED MASTER EQUATION (1)

| Symbol | Meaning | PSO kernel | SCA kernel |
|---|---|---|---|
| $m$ | inertial mass (memory order) | $m = 1$ (second order) | $m \to 0$ (overdamped limit, first order) |
| $\gamma$ | damping coefficient (appears only in the continuous form and is absorbed into the update coefficients upon discretization) | $1 - w$ | 1 |
| $-\nabla\Phi$ | restoring force toward the local attractor | $\varphi\,(p - x), \varphi = c_1 r_1 + c_2 r_2$ (stochastic stiffness) | $c\,(l_{best} - x_t)$ |
| $F_{osc}$ | multiplicative periodic forcing | none | $a_t \cdot s_t \cdot r_{2,t} \cdot \lvert x_t - l_{best} \rvert$ |
| $\xi_{kick}$ | threshold-triggered impulsive escape term | driven by the same slow channel | same as left |
| $A$ | slow adaptation variable (LIF–reset) | does not enter Eq. (1); defined by Eq. (6) and coupled via $\xi_{kick}$ | same as left |
| $\eta$ | stochastic fluctuation (illustrative) | multiplicative (acting on stiffness) | multiplicative (acting on forcing amplitude) |
| $x^*$ | local attractor | ring $K$-neighborhood $l_{best}$ | same as left |

The overdamped limit $m \to 0$ gives the first-order oscillatory kernel:

$$x_{t+1} = x_t + a_t \cdot s_t \cdot r_{2,t} \cdot |x_t - l_{best}| + c(l_{best} - x_t) \tag{3}$$

Here, Eqs. 2 and 3 omit the particle subscript $i$ for brevity. $x_t$ and $v_t$ are the position and velocity of a particle. $pb$ is its personal best (individual memory; the global best is not used in the update and serves only as an output record). $l_{best}$ is the local best within the ring neighborhood. $\varphi_p = c_1 r_1 + c_2 r_2$ is the stochastic stiffness (abbreviated as $\varphi$ in Section III-B). $w$ is the inertia weight, and $c_1$ and $c_2$ are the acceleration coefficients. $r_1$ and $r_2$ are uniform random numbers on [0, 1], resampled each generation, following the notational conventions of their respective literatures with different semantics: in Eq. 2 they act on attractor displacements, while in Eq. 3, $r_2$ multiplies the oscillation amplitude. $s_t$ takes $sin(\theta_t)$ or $cos(\theta_t)$ with equal probability, $\theta_t \sim U(0,2\pi)$. $a_t$ is the exogenous gain schedule, and $c$ is the recovery coefficient.

To forestall over-interpretation of Eq. 1, four clarifications are in order. (1) First, the within-kernel difference at the dynamical level lies in the two variables $(m,\ F_{\text{osc}})$, not in $m$ alone; the single-controlled-variable statement holds at the algorithm level (ablation in Section IV-B). (2) Second, the noise is multiplicative rather than additive: $\eta$ is illustrative only, the actual randomness being carried by $\varphi_p$, $\theta_t$, and $r_{2,t}$. (3) Third, the ring topology is defined in index space rather than position space, and no topology-preserving property is claimed. (4) Fourth, both update operators contain only relative terms and are translation-equivariant; boundary truncation, defined in a fixed coordinate system, is the sole exception.

## *B. The Two Embodiments: Kernel Selection and Analysis*

***Kernel selection.*** The value of a controlled comparison depends on the purity of the contrast, which in turn depends on the properties of the two kernels themselves. This paper chooses the inertial kernel of PSO and the oscillatory kernel of SCA on three conditions.

(1) First, both are published algorithms with independent design motivations [8], [9], not constructed ad hoc for comparison.

(2) Second, the difference in order is explicit: the inertial kernel retains a velocity memory term and is strictly second-order, while the oscillatory kernel has no memory term and is driven entirely by multiplicative sinusoidal forcing, a first-order oscillatory kernel in the literal sense.

(3) Third, the peripheral components are isomorphic: position and attractor elements correspond one to one across Eqs. 2 and 3, and the gain schedule, peculiar to the oscillatory kernel, is replaced by a constant inertia weight on the inertial side. Most velocity-free algorithms are difference- or gradient-form updates whose oscillation remains nominal. SCA is a rare structurally minimal first-order oscillatory kernel, around which, to our best knowledge, no improvement work has attempted a kernel rebuild.

***Kernel analysis.*** The two kernels draw their stability from different sources, the contrast being the starting point of the laws derived in this paper. Under a deterministic simplification of Eq. 2 ($\varphi$ constant, attractor static, position denoted by $p$), we obtain $\Delta^2 x_t = -(1 - w)\,\Delta x_{t-1} - \varphi\,(x_t - p)$ , whose characteristic equation is:

$$\lambda^2 - (1 - \varphi + w)\,\lambda + w = 0 \tag{4}$$

By the Jury criterion (the algebraic criterion for characteristic roots inside the unit circle), the stability region is $0 < \varphi < 2(1 + w)$ with $0 \leq w < 1$. At the working point $w = 0.7, \varphi = 1.4$ (the mean stiffness at $c_1 = c_2 = 1.4$), we have $\lambda = 0.15 \pm 0.823\,i, |\lambda| = \sqrt{w} \approx 0.837$, and an argument of about $\pm 80°$: the particle loses about 16% of its amplitude per step (a time constant of about 5.6 steps) while rotating about 80° around the anchor per step (a period of about 4.5 steps). In the algorithm, the stochastic stiffness $\varphi \in (0, 2.8)$ stays inside the stability region (0, 3.4) throughout.

The inertial kernel is therefore an intrinsically underdamped spiral sink, where a sink is an attractor that trajectories spiral into spontaneously without external maintenance, and underdamped means that the per-step decay accompanies rotation about the attractor. In this picture, premature convergence is nothing but the fast capture of the spiral sink [5].

For Eq. 3, the conditional moments follow from $E[s_t] = 0$ and $E[s_t^2] = 1/2$ (sine and cosine equally likely over the full period) together with $E[r_{2,t}^2] = 1/3$: $\mathrm{E}[\Delta x \mid x] = c\,(p - x)$ gives a mean contraction rate $1 - c$, and $\mathrm{Var}[\Delta x \mid x] = a^2(x - p)^2/6$. The stepwise multiplier of the second moment of the displacement is:

$$\rho(a, c) = (1 - c)^2 + a^2/6 \tag{5}$$

Mean-square contraction holds if and only if $\rho(a, c) < 1$, i.e., $a^2 < 6c\,(2 - c)$, with two consequences.

(1) First, for the standard SCA ($c = 0$), the multiplier is $1 +$

$a^2/6 \geq 1$ identically: the kernel is structurally expansive, no intrinsic attracting sink exists, and convergence relies entirely on the motion stagnation brought by the selection operator and the gain annealing. The lagging benchmark performance of SCA reported in Section IV is thus structural, a property that to our knowledge the community has not attended to.

(2) Second, to carry the slow adaptation channel, the kernel itself must converge between two consecutive channel injections, which by Eq. 3 yields a design constraint on the recovery term (hereafter the kernel correction) derived from analysis alone: with $c = 0.7$, the stability boundary is $a < \sqrt{6c\,(2-c)} \approx 2.34$, covering the whole linear annealing $a \leq a_{max} = 2$, so the kernel is mean-square contracting under all gain schedules. The value $c = 0.7$ is thus fixed by analysis, not tuned post hoc. The applicability of the mean-square criterion to multiplicative processes is examined in Section V-A. Figure 1 presents the closed-form analysis.

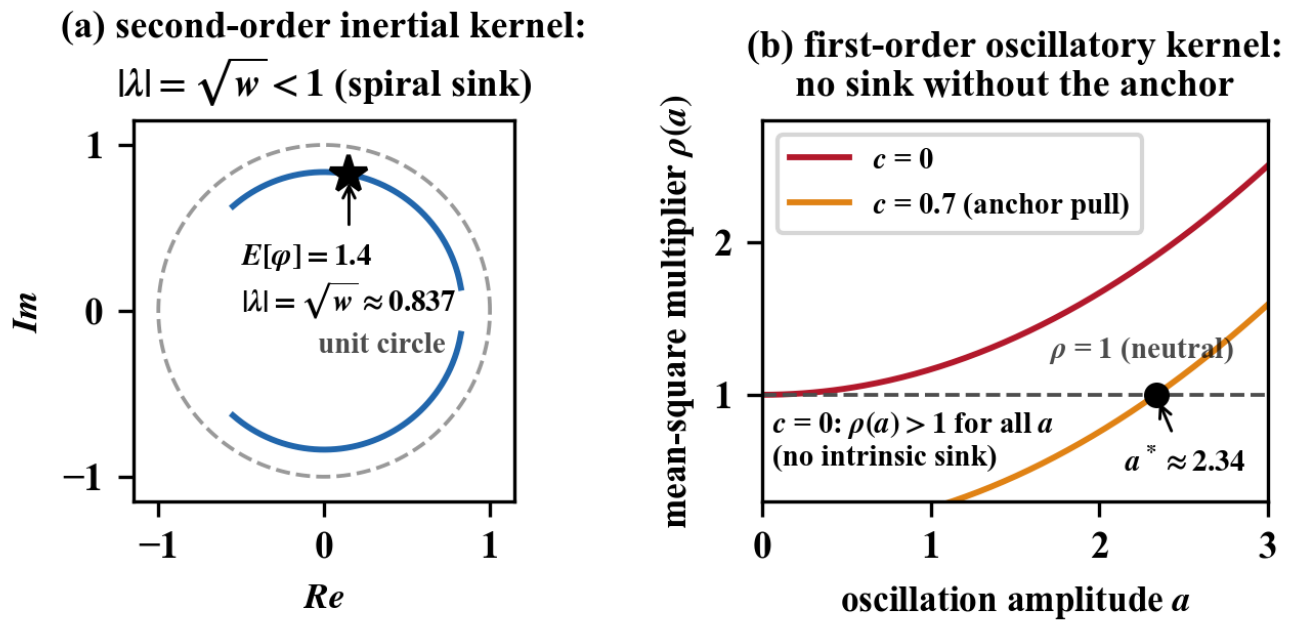

**Fig. 1.** Composite figure of the kernel analysis. (a) Eigenvalue trajectories of the inertial kernel with the stability region and the working point. (b) Mean-square multiplier curve of the oscillatory kernel with the boundary $a^* = 2.34$.

❑ ***Two law-level predictions.***

The above contrast leads to two a priori inferences, constituting the central laws of this paper.

***Prediction A* (kernel dependence of channel value):** on the self-stabilizing inertial kernel, the slow channel is an exploration regulator superimposed on the attracting sink, whereas on the structurally expansive oscillatory kernel, its threshold escape is the key mechanism sustaining the search; channel removal should therefore degrade the oscillatory side markedly while leaving the inertial side largely insensitive.

***Prediction B* (reversed rhythm):** too fast a channel repeatedly interrupts the approach of the spiral sink, and too slow a channel leaves the collapsed oscillatory population without escape, so the optimal periods of the two kernels should differ in opposite directions: there exists a short period that harms the inertial kernel, and a long one that harms the oscillatory kernel.

Both predictions are tested in Section IV, by ablation and dose-response respectively. The wording of *Prediction B* is deliberately conservative, claiming only that significantly harmful period settings exist in opposite directions, not a full characterization of the optimal curve.

## *C. The Neural Mechanism: Slow Adaptation Channel and Shared Components*

***Slow adaptation channel.*** The channel is the core borrowed mechanism, designed from the SFA-induced destabilization of the static bump in CANN [7]; the computational roles of attractor and integrator networks are systematically reviewed in [40]. Translated into optimization, the channel acts as a slow subsystem of integration, leakage, firing, and reset:

$$
\begin{gathered}
Improvement\ \big(f(x_i) < f(pb_i)\,(1-\varepsilon)\big): A_i \leftarrow A_i\,(1-\beta) \\
Stagnation: A_i \leftarrow A_i + \alpha \\
Firing\ (A_i > A_{thresh}): x_i \leftarrow x_i + A_i \cdot d_s \cdot d_i,\ \ A_i \leftarrow 0
\end{gathered}
\tag{6}
$$

Here, $A_i$ is the stagnation accumulation variable of particle $i$, $d_i$ a unit direction, $d_s$ the step-size scale, and $\varepsilon$ the relative tolerance of the improvement criterion. The channel parameters are identical item by item in the two algorithms: channel time constant $T$=100 (with $\alpha = 1/T$ and $\beta = 0.1/T$), $A_{thresh} = 1$, $\varepsilon = 10^{-6}$, and $d_s = 1$.

Compared with the standard LIF model [6], the channel differs in four points: (1) event-driven rather than continuous-time accumulation; (2) event-gated leakage occurring only upon improvement; (3) variable output magnitude equal to $A$ at firing; (4) only indirect, weak coupling among particles through $l_{best}$. Its value lies in the falsifiable quantitative predictions it yields rather than in analogy.

❑ ***Quantitative Predictions 1-3 (derived from the channel).***

***Prediction 1* (dwell time):** from reset to firing, called the dwell time, pure stagnation adds a net $\alpha$ per generation, crossing the threshold at about $T \cdot A_{thresh} = 100$ generations.

***Prediction 2* (kick magnitude):** as $A$ crosses the threshold only in $+\alpha$ increments, at firing $A \in (A_{thresh}, A_{thresh} + \alpha]$, and the kick displacement falls within (1.0, 1.01] coordinate units.

***Prediction 3* (firing rhythm):** firing is an approximately periodic threshold process whose Fano factor (the count variance-to-mean ratio, relative to a Poisson process) over a 100-generation counting window should be $O(1)$, with no power-law tail in the interval distribution; independent homogeneous firing would give about 1, and global synchronization far below 1.

***Shared peripheral components.*** The two embodiments share all of the following components, whose neurodynamics-mapping semantics are given in Table II.

(1) *Ring-topology $l_{best}$:* particles are arranged in a ring by index, and the local attractor of particle $i$ is the best personal best within its neighborhood $N_K(i)$, i.e., $l_{best}^{i} \leftarrow argmin_{j \in N_K(i)} f(pb_j)$, a hard winner-take-all (WTA) local competition in index space.

(2) *K adaptation:*

$$
K = K_{min} + (K_{max} - K_{min})\left(1 - min\left(\frac{mean(A)}{A_{thresh}}, 1\right)\right) \tag{7}
$$

This paper takes $K_{min} = 5$ and $K_{max} = 7$. $mean(A)$ is the population-average accumulation: heavier stagnation shrinks the neighborhood and localizes information, functionally resembling a coupling-radius adjustment.

(3) *Boundary handling:* truncation after the kernel move and again after the kick-out, identical in the two embodiments.

(4) *Elite update:* per-particle hard replacement of the personal best, with no acceptance criterion.

(5) *Evaluation budget:* $N$ evaluations after the kernel move plus one re-evaluation per fired particle, giving $N + n_{triggered}$ per generation ($n_{triggered}$ is the number of firings in that generation), identical in the two embodiments.

TABLE II
COMPONENT-LEVEL NEURAL MAPPING DESIGN (LEVEL A: STRUCTURAL ISOMORPHISM; LEVEL B: FUNCTIONAL ANALOGY)

| Component | Neurodynamics mapping | Level |
| --- | --- | --- |
| $A$ accumulator | LIF-reset system; corresponds to the SFA mechanism | A |
| Threshold reset | Reset after firing | A |
| $argmin\, l_{best}$ | Hard WTA local competition | A |
| Ring topology | Ring graph $C_N^K$ in index space (high clustering, path length $O(N/K)$); akin to local lateral coupling | A (graph property) / B (functional) |
| $K$ adaptation | Functionally similar to coupling-radius adjustment | B |
| Kick-out | Threshold-driven escape event (escape semantics=relative scale) | B |

❑ ***Quantitative Predictions 4-7 (derived from components).***

***Prediction 4* (relative scale of escape):** the kick-out semantics rely on relative scale rather than absolute step size, and at firing, with the population usually collapsed, the kick magnitude should far exceed the population spread (kick magnitude/spread$\gg 1$).

***Prediction 5* (population-level response delay):** significant changes of $mean(A)$, the input of the $K$ adaptation, are driven by kick-out events propagating along the ring; with $\tau_{prop}$ denoting the typical generations for information to cross one neighborhood scale, the interface response should take $O(\tau_{prop})$ generations, far slower than the single-generation timescale.

***Prediction 6* (interface coupling direction):** heavier stagnation gives a larger $mean(A)$ and a smaller neighborhood, so $K$ should be anti-correlated with $mean(A)$.

***Prediction 7* (structural inactivation):** an amplitude-gain modulation introduced during development, which amplifies the next oscillation step when $A$ crosses the threshold, should remain permanently inactive (boost identically 0) under the same-generation timing, in which $A$ is reset in the very generation it crosses, and is not counted as an effective component.

Two implementation details were fixed at the design stage. (1) The kick-out direction comes from a unit-direction generator (Mantegna sampling with normalization, giving a sparse axial preference), while the step size $A \cdot d_s$ is of fixed absolute scale. (2) Firing occurs in the same generation as the kernel move, placed after it in the ordering (vectorized timing), with the two embodiments aligned on this timing, a product of the stepwise ablation during development (Section V-C).

## *D. Instantiation of the Controlled Pair: AD-PSO and AD-SCA*

Loading the Section III-C channel and shared components onto the two kernels (Section III-B) yields AD-PSO and AD-SCA, which share all channel parameters and peripheral components, leaving the dynamical order of the motion kernel as the only essential controlled variable at the algorithm level. The audit of definition deviations is summarized in Table III.

**AD-PSO:** kernel parameters $w = 0.7$, $c_1 = c_2 = 1.4$. Ring topology, slow channel, $K$ adaptation, and unit-direction kick generator as in Part C.

**AD-SCA:** kernel parameters $a_{max} = 2.0$, $c = 0.7$, with the gain following a linear annealing schedule $a_t = a_{max}(1 - t/T_{max})$, $T_{max}$ being the maximum number of generations converted from the function evaluation budget. The reference term adopts the translation-equivariant form $r_2\,|x - l_{best}|$ in place of the standard SCA's $|r_3 p - x|$, whose dependence on the coordinate origin systematically degrades performance when the optimum deviates from the origin, a bias independently confirmed in [33]: the absolute-value structure is kept, and the reference term rewritten rather than the operator modified. The ring topology, slow channel, and $K$ adaptation are identical item by item with the AD-PSO side; the kick fires in the same generation as the kernel move, with re-truncation after the kick; and the amplitude-gain modulation, per *Prediction 7*, is not counted as an effective component, with Section IV-D verifying that its activation is identically zero.

TABLE III
AUDIT SUMMARY OF DEFINITION DEVIATIONS OF THE CONTROLLED PAIR

| No. | Component | Standard implementation | Our implementation | Rationale and treatment |
| --- | --- | --- | --- | --- |
| 1 | PSO neighborhood topology | global best | ring-topology local best $l_{best}$ | literature precedent [18]; the independent contribution is measured by the ablation in Section IV-B |
| 2 | PSO neighborhood size | fixed | $K$ adaptation with population stagnation per Eq. (7) | the independent contribution is measured by the $-K$-adaptation ablation step in Section IV-B |
| 3 | PSO slow adaptation channel | none | accumulation, firing, and kick-out per Eq. (6) | channel-removal ablation (Section IV-B) |
| 4 | PSO kick direction | no kick mechanism | unit direction, fixed step size (*Part C*) | the value of the kick is measured together with the channel via the −channel ablation step in Section IV-B |
| 5 | PSO kernel parameters | constriction-coefficient convention | $w = 0.7$, $c_1 = c_2 = 1.4$ | positioning within the stability region, see Eq. (4) |
| 6 | PSO per-generation evaluation count | $N$ per generation | $N + n_{triggered}$ per generation | comparison on the basis of the function evaluation budget |
| 7 | SCA reference term | $\lvert r_3\, p - x \rvert$, origin-dependent | $r_2\,\lvert x - l_{best} \rvert$, translation-equivariant | independent evidence of the origin-dependence bias [33]; ablation in Section IV-B |
| 8 | SCA neighborhood structure | global best | ring-topology local best with $K$ adaptation | same type and parameters as items 1 and 2 |
| 9 | SCA slow adaptation channel | none | identical item by item with item 3 | same as item 3 |
| 10 | SCA kernel correction | None ($c = 0$) | $c = 0.7$ | a priori stability constraint, Eq. (5) |
| 11 | SCA kick timing | no kick mechanism | same-generation firing, with re-truncation after the kick | timing aligned with the PSO side |
| 12 | SCA amplitude-gain modulation | none | introduced during development, structurally inactive under the same-generation timing | not counted as an effective component; verification in Section IV-D |

***Algorithm 1*** gives the pseudocode of the shared main loop: one and the same main loop, in which only the kernel-move step differs between the kernels.

**Algorithm 1** AD-PSO / AD-SCA

**Input:** objective function $f$, dimension $D$, population size $N_p$, search domain $[lb, ub]^D$, budget FE

**Shared parameters:** $T = 100$, $\alpha = 1/T$, $\beta = 0.1/T$, $A_{\text{thresh}} = 1.0$, $\varepsilon = 10^{-6}$, $d_s = 1$, $K_{\min} = 5$, $K_{\max} = 7$

**Kernel parameters:** PSO side $w = 0.7$, $c_1 = c_2 = 1.4$; SCA side $a_{\max} = 2.0$, $c = 0.7$

Initialize $x_i \sim U(lb, ub)^D$ (PSO side also initialize $v_i$); evaluate; $pb_i \leftarrow x_i$; $A_i \leftarrow 0$<br>
**while** FE $<$ budget **do**<br>
$\quad K \leftarrow$ Eq. (7) $\triangleright$ $K$ adaptation<br>
$\quad l^i_{\text{best}} \leftarrow \arg\min_{j \in N_K(i)} f(pb_j)$ $\triangleright$ ring-topology hard WTA<br>
$\quad$ **Kernel move** (choose one):<br>
$\quad$ PSO: $v_i \leftarrow w\, v_i + c_1\, r_1\, (pb_i - x_i) + c_2\, r_2\, (l^i_{\text{best}} - x_i)$; $x_i \leftarrow x_i + v_i$<br>
$\quad$ SCA: $a_t \leftarrow a_{\max}\, (1 - t/T_{\max})$; $x_i \leftarrow x_i + a_t\, s_i\, r_{2,i}\, |x_i - l^i_{\text{best}}| + c|l^i_{\text{best}} - x_i|$<br>
$\quad$ clip($x$); evaluate the whole population ($N_p$ FEs)<br>
$\quad$ **if** $f(x_i) < f(pb_i)\,(1 - \varepsilon)$ **then** $A_i \leftarrow A_i\,(1 - \beta)$<br>
$\quad$ **else** $A_i \leftarrow A_i + \alpha$<br>
$\quad$ **end if**<br>
$\quad$ **if** $A_i > A_{\text{thresh}}$ **then** $x_i \leftarrow x_i + A_i\, d_s\, d_i$; $A_i \leftarrow 0$; clip; re-evaluate the fired particles<br>
$\quad$ **end if**<br>
$\quad$ update $pb$ and the best individual<br>
**end while**

The ablation-chain terminal steps adopt the standard parameter sets of the respective literatures (Table III): the PSO-side −channel step ends at standard PSO, and the SCA-side terminal step ends both at the node with kernel corrections stripped and at native SCA, all being composite removals combining mechanism removal with endpoint convention. Mechanism pricing is based on single-removal steps within the chain (AD-SCA side: $K$ adaptation first, then channel; AD-PSO side cross-checked by reverse-order removal), and the attribution boundaries of the composite steps are registered in Section IV-B and Section V-B.

The controlled pair is not the only possible pairing: this paper claims minimality and naturalness, leaving extrapolation to other kernels as future work (Section V-D). Nor were the two algorithms assembled for comparison: they were developed independently along their own routes (Section V-C), and the audit in Table III shows that every residual asymmetry between the standard implementations and ours is registered and independently measurable by the ablations of Section IV-B.

## IV. Results and Analysis

This section follows the argument structure announced in Section III: Section IV-A examines whether the transfer succeeds, Section IV-B tests *Prediction A* (kernel dependence of channel value), Section IV-C tests *Prediction B* (reversed rhythm), and Section IV-D verifies Quantitative *Predictions 1-7* (whether the mappings hold). Together they support one central law: the value of the slow adaptation channel and its optimal working rhythm are determined by the dynamical order of the kernel.

The benchmark is the full CEC2022 single-objective bound-constrained test suite (F1–F12) [12] at D=10 and D=20, with search domain $[-100, 100]^D$. Each configuration is run 30 times independently, terminating at 200,000 (D=10) or 500,000 (D=20) function evaluations per the official CEC2022 recommendation. Seeds are constructed from a benchmark base value, the run index, the function index, and the dimension, and are shared by the two algorithms. Errors are floored at $10^{-10}$. The functions are implemented with opfunu 1.0.1 [41]. Its extension of the Schwefel function beyond the search domain deviates from the CEC2022 standard [12] and is corrected accordingly.

The competitors are standard PSO [8], wDecay PSO (inertia weight decreasing linearly from 0.9 to 0.4 [19]), native SCA [9], AD-PSO, and AD-SCA. Pairwise comparisons use the Wilcoxon signed-rank test at the 0.05 significance level, and the overall significance structure follows the Friedman test with Nemenyi post-hoc analysis [42].

For ablations and dose experiments, $\Delta = log_{10}$ (median error of variant/median error of full algorithm), the medians being taken over the 30 runs per dataset first. $\Delta > 0$ marks a contributing mechanism (removal degrades). Ablation steps follow Section III-D, mechanism pricing uses single-removal steps with the channel cross-checked by reverse-order removal (Section IV-B), and mapping verification uses instrumented experiments (Section IV-D).

### *A. Neural System Transfer Performance*

The first question is whether the neural mechanism can be loaded into the two embodiments. The significance structure over the merged 24 datasets is shown in Figure 2, the convergence curves in Figure 3, the main results and per-function rank patterns in Figure 4, with the pairwise Wilcoxon summary in Table IV.

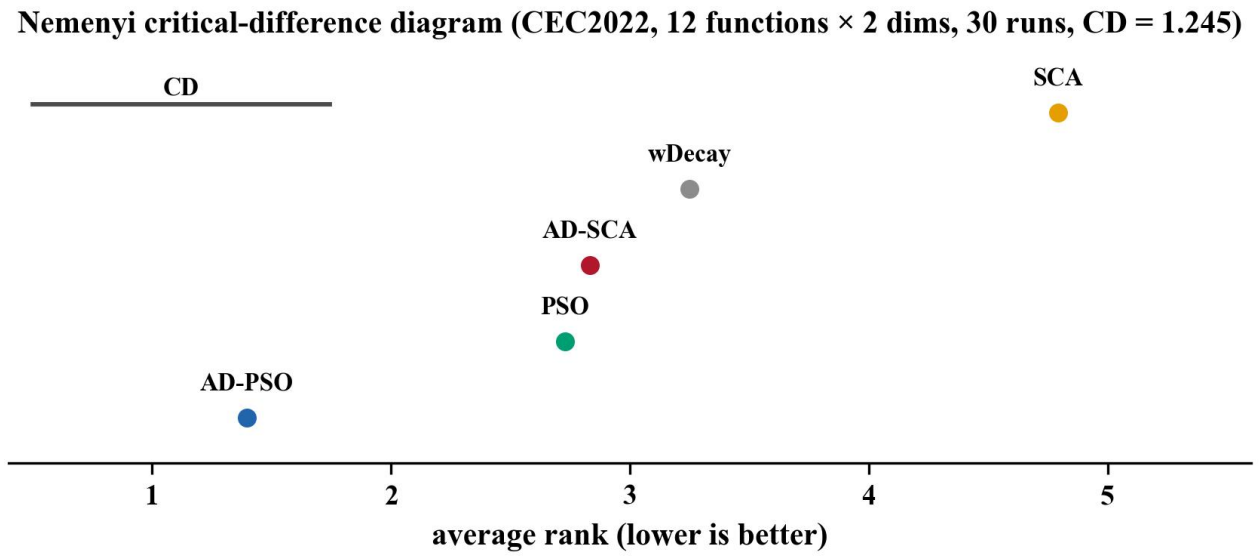

**Fig. 2.** Nemenyi CD diagram, average ranks over the 24 groups.

TABLE IV
Summary of pairwise Wilcoxon signed-rank tests (at the 0.05 significance level; wins/ties/losses)

| Test (head-to-head) | D=10 | D=20 | Pooled |
| --- | --- | --- | --- |
| AD-PSO vs. PSO | 9/2/1 | 11/1/0 | 20/3/1 |
| AD-PSO vs. wDecay PSO | 10/1/1 | 12/0/0 | 22/1/1 |
| AD-PSO vs. AD-SCA | 7/5/0 | 9/0/3 | 16/5/3 |
| AD-SCA vs. SCA | 10/2/0 | 11/1/0 | 21/3/0 |
| AD-SCA vs. PSO | 2/5/5 | 7/2/3 | 9/7/8 |
| AD-SCA vs. wDecay PSO | 5/2/5 | 7/1/4 | 12/3/9 |

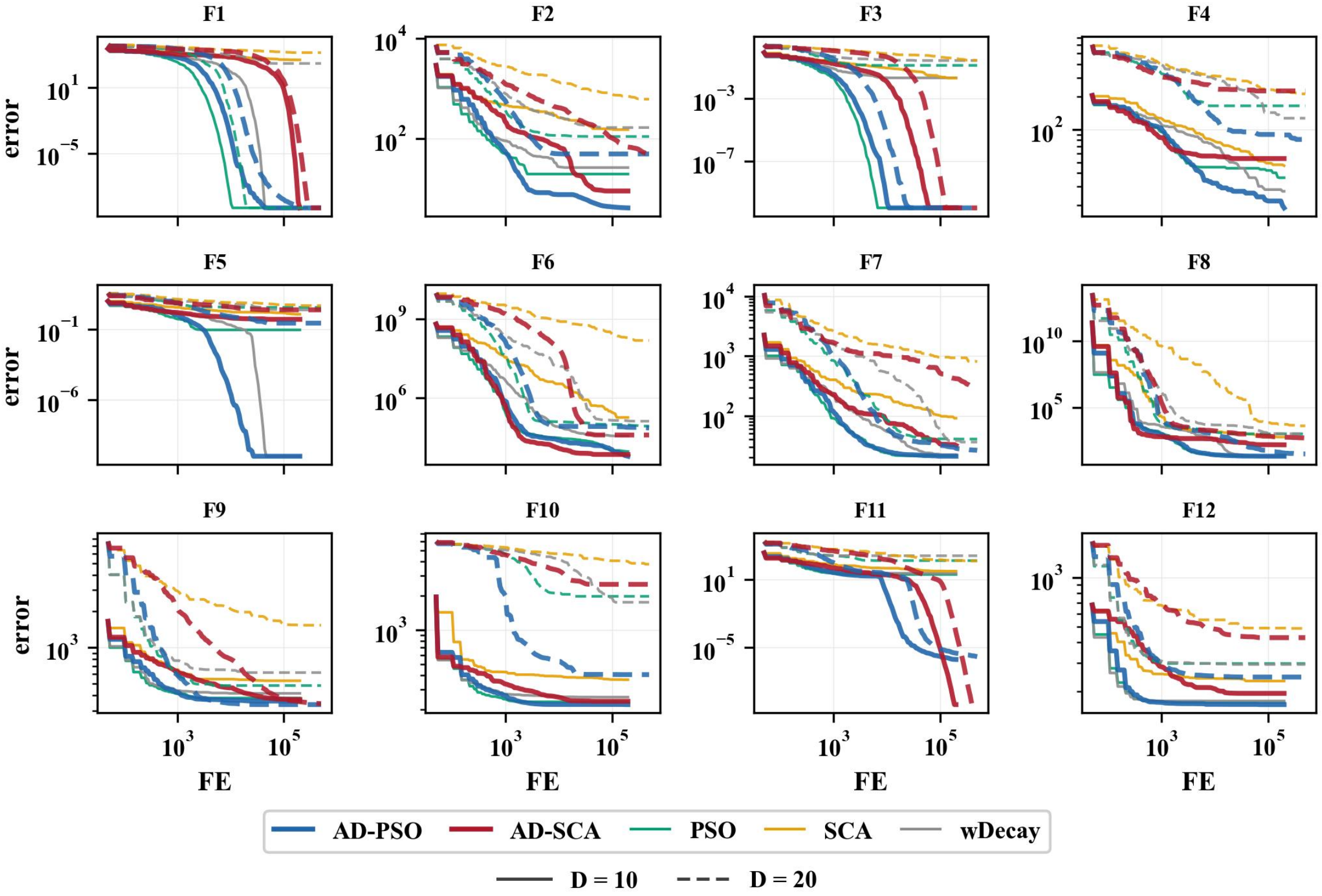

**Fig. 3.** Convergence curves of all competitors on CEC2022, D=10 and D=20 (median over 30 runs).

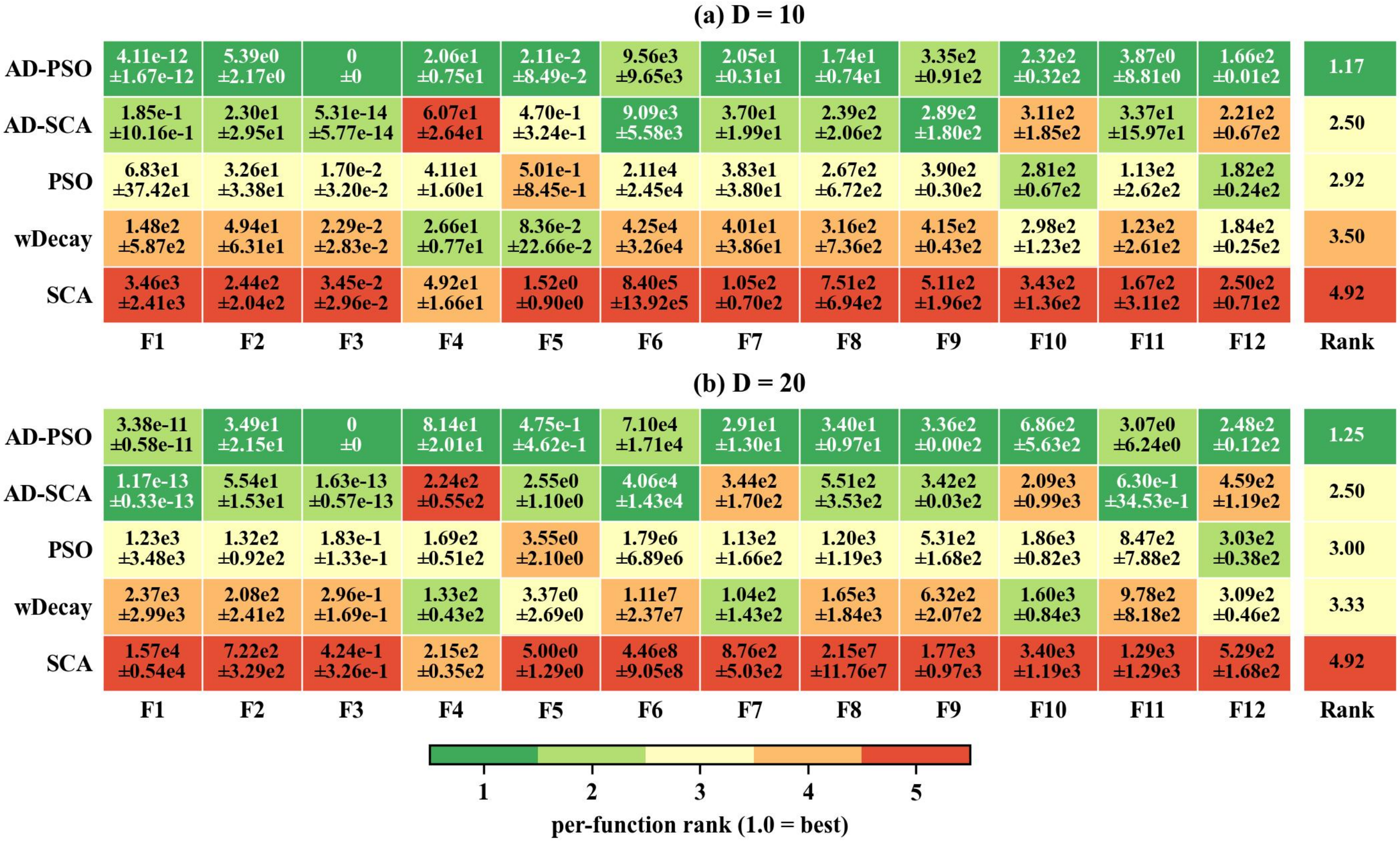

**(a) D = 10**

| | F1 | F2 | F3 | F4 | F5 | F6 | F7 | F8 | F9 | F10 | F11 | F12 | Rank |
|---|---|---|---|---|---|---|---|---|---|---|---|---|---|
| AD-PSO | 4.11e-12 ±1.67e-12 | 5.39e0 ±2.17e0 | 0 ±0 | 2.06e1 ±0.75e1 | 2.11e-2 ±8.49e-2 | 9.56e3 ±9.65e3 | 2.05e1 ±0.31e1 | 1.74e1 ±0.74e1 | 3.35e2 ±0.91e2 | 2.32e2 ±0.32e2 | 3.87e0 ±8.81e0 | 1.66e2 ±0.01e2 | 1.17 |
| AD-SCA | 1.85e-1 ±10.16e-1 | 2.30e1 ±2.95e1 | 5.31e-14 ±5.77e-14 | 6.07e1 ±2.64e1 | 4.70e-1 ±3.24e-1 | 9.09e3 ±5.58e3 | 3.70e1 ±1.99e1 | 2.39e2 ±2.06e2 | 2.89e2 ±1.80e2 | 3.11e2 ±1.85e2 | 3.37e1 ±15.97e1 | 2.21e2 ±0.67e2 | 2.50 |
| PSO | 6.83e1 ±37.42e1 | 3.26e1 ±3.38e1 | 1.70e-2 ±3.20e-2 | 4.11e1 ±1.60e1 | 5.01e-1 ±8.45e-1 | 2.11e4 ±2.45e4 | 3.83e1 ±3.80e1 | 2.67e2 ±6.72e2 | 3.90e2 ±0.30e2 | 2.81e2 ±0.67e2 | 1.13e2 ±2.62e2 | 1.82e2 ±0.24e2 | 2.92 |
| wDecay | 1.48e2 ±5.87e2 | 4.94e1 ±6.31e1 | 2.29e-2 ±2.83e-2 | 2.66e1 ±0.77e1 | 8.36e-2 ±22.66e-2 | 4.25e4 ±3.26e4 | 4.01e1 ±3.86e1 | 3.16e2 ±7.36e2 | 4.15e2 ±0.43e2 | 2.98e2 ±1.23e2 | 1.23e2 ±2.61e2 | 1.84e2 ±0.25e2 | 3.50 |
| SCA | 3.46e3 ±2.41e3 | 2.44e2 ±2.04e2 | 3.45e-2 ±2.96e-2 | 4.92e1 ±1.66e1 | 1.52e0 ±0.90e0 | 8.40e5 ±13.92e5 | 1.05e2 ±0.70e2 | 7.51e2 ±6.94e2 | 5.11e2 ±1.96e2 | 3.43e2 ±1.36e2 | 1.67e2 ±3.11e2 | 2.50e2 ±0.71e2 | 4.92 |

**(b) D = 20**

| | F1 | F2 | F3 | F4 | F5 | F6 | F7 | F8 | F9 | F10 | F11 | F12 | Rank |
|---|---|---|---|---|---|---|---|---|---|---|---|---|---|
| AD-PSO | 3.38e-11 ±0.58e-11 | 3.49e1 ±2.15e1 | 0 ±0 | 8.14e1 ±2.01e1 | 4.75e-1 ±4.62e-1 | 7.10e4 ±1.71e4 | 2.91e1 ±1.30e1 | 3.40e1 ±0.97e1 | 3.36e2 ±0.00e2 | 6.86e2 ±5.63e2 | 3.07e0 ±6.24e0 | 2.48e2 ±0.12e2 | 1.25 |
| AD-SCA | 1.17e-13 ±0.33e-13 | 5.54e1 ±1.53e1 | 1.63e-13 ±0.57e-13 | 2.24e2 ±0.55e2 | 2.55e0 ±1.10e0 | 4.06e4 ±1.43e4 | 3.44e2 ±1.70e2 | 5.51e2 ±3.53e2 | 3.42e2 ±0.03e2 | 2.09e3 ±0.99e3 | 6.30e-1 ±34.53e-1 | 4.59e2 ±1.19e2 | 2.50 |
| PSO | 1.23e3 ±3.48e3 | 1.32e2 ±0.92e2 | 1.83e-1 ±1.33e-1 | 1.69e2 ±0.51e2 | 3.55e0 ±2.10e0 | 1.79e6 ±6.89e6 | 1.13e2 ±1.66e2 | 1.20e3 ±1.19e3 | 5.31e2 ±1.68e2 | 1.86e3 ±0.82e3 | 8.47e2 ±7.88e2 | 3.03e2 ±0.38e2 | 3.00 |
| wDecay | 2.37e3 ±2.99e3 | 2.08e2 ±2.41e2 | 2.96e-1 ±1.69e-1 | 1.33e2 ±0.43e2 | 3.37e0 ±2.69e0 | 1.11e7 ±2.37e7 | 1.04e2 ±1.43e2 | 1.65e3 ±1.84e3 | 6.32e2 ±2.07e2 | 1.60e3 ±0.84e3 | 9.78e2 ±8.18e2 | 3.09e2 ±0.46e2 | 3.33 |
| SCA | 1.57e4 ±0.54e4 | 7.22e2 ±3.29e2 | 4.24e-1 ±3.26e-1 | 2.15e2 ±0.35e2 | 5.00e0 ±1.29e0 | 4.46e8 ±9.05e8 | 8.76e2 ±5.03e2 | 2.15e7 ±11.76e7 | 1.77e3 ±0.97e3 | 3.40e3 ±1.19e3 | 1.29e3 ±1.29e3 | 5.29e2 ±1.68e2 | 4.92 |

**Fig. 4.** Main results and per-function rank patterns at D=10 and D=20. Each cell reports the result (mean ± std over 30 runs, normalized scientific notation) and the rank of the mean error among the five competitors (1.0 is best); the right columns give the per-dimension average ranks.

The average ranks over the merged 24 datasets are 1.208 for AD-PSO, 2.500 for AD-SCA, 2.958 for PSO, 3.417 for wDecay PSO, and 4.917 for native SCA. The Nemenyi critical difference (CD) is 1.245. The significance structure has three layers: AD-PSO leads alone; AD-SCA, PSO, and wDecay PSO form a middle cluster without mutual significant differences; native SCA trails alone. The per-dimension view (12 groups, CD=1.761) is consistent, with AD-PSO first on average in both cases (1.167 at D=10, 1.250 at D=20). The pairwise Wilcoxon records (wins/ties/losses over 12 functions) supply the primary evidence:

(1) AD-SCA vs. native SCA: 10/2/0 (D=10) and 11/1/0 (D=20), the same slow channel raising the SCA line from the bottom of the five algorithms into the middle cluster.

(2) AD-PSO vs. standard PSO: 9/2/1 (D=10) and 11/1/0 (D=20); vs. wDecay PSO: 10/1/1 (D=10) and 12/0/0 (D=20).

(3) Between the two embodiments, AD-PSO vs. AD-SCA: 7/5/0 (D=10) and 9/0/3 (D=20). Their average-rank difference, 1.292, is slightly above the merged CD of 1.245 but not significant per-dimension; the position of AD-SCA should be read as entering the significance cluster where the PSO family resides, not as surpassing AD-PSO.

As for computational cost, under the same evaluation budget the median runtime of AD-SCA is 0.98× that of AD-PSO (identical across dimensions), while native SCA takes about 1.09× that of AD-SCA. The channel and ring overhead is negligible, and the performance gaps above do not come from computation time.

Examining function by function, Figure 4 shows a three-layer structure. (1) The 19 cells dominated by AD-PSO cover F1–F5, F7, F8, F10, and F12, spanning unimodal, basic multimodal, and some hybrid and composition landscapes, where the underdamped convergence of the inertial kernel with channel fine-tuning prevails, producing the two extremes of the whole table: a mean error of $4.1×10^{-12}$ on F1 (D=10) and exactly 0 on F3. (2) AD-SCA flips the lead on F6 and F9 (D=10) and on F1, F6, and F11 (D=20), concentrated on hybrid (F6) and composition (F9, F11) landscapes plus the high-dimensional unimodal F1: a relative advantage of the oscillatory kernel plus channel on specific landscapes and dimensions. (3) On F9 (D=20) the mean errors are nearly tied and the F12 gap lies within the standard deviation: the two embodiments fight closely, as the shared components make them behave alike on same-family landscapes, the very premise for attribution in a controlled comparison.

Scaling up the dimension changes the relative position of AD-SCA: against standard PSO, its Wilcoxon record turns from 2/5/5 at D=10 into 7/2/3 at D=20, and against wDecay PSO from 5/2/5 into 7/1/4, with five verdicts (F2, F3, F5, F6, F8) upgraded in the former. We read this as a conditional observation, that the relative advantage of the oscillatory-kernel-plus-channel combination grows with dimension; the mechanism is left as future work.

Transfer feasibility is thus verified on all 24 datasets, the channel bringing statistically significant gains on both kernels and both embodiments remaining competitive. The claim of transferability is for now limited to these two kernels, its boundary registered in Section V-D.

## *B. Test Prediction A: Kernel Dependence of Channel Value*

The kernel analysis of Section III-B infers that the inertial kernel is self-stabilizing, with the channel as an exploration regulator, whereas the oscillatory kernel is structurally expansive, with the channel as the main force of convergence. *Prediction A* therefore expects the two embodiments to degrade very differently upon channel removal. The formal ablation covers all 24 datasets (12 functions×2 dimensions, 30 runs each), with mechanism pricing based on single-removal steps: the AD-SCA side removes the $K$ adaptation first and then the channel, and the AD-PSO side is cross-checked by reverse-order removal. The results are given in Table V and Figure 5, with three observations.

TABLE V
SUMMARY OF MECHANISM PRICING FROM THE ABLATION

| Algorithm | Ablation step | $\Delta$ Median | Significantly beneficial | Significantly harmful | Floor cells |
| --- | --- | --- | --- | --- | --- |
| AD-PSO | −$K$ adaptation | +0.00 | 1/24 | 0/24 | 5 |
| AD-PSO | −ring+WTA | +0.01 | 13/24 | 1/24 | 5 |
| AD-PSO | −channel | +0.00 | 10/24 | 1/24 | 6 |
| AD-SCA | −kernel correction | −0.53 | 0/24 | 24/24 | 0 |
| AD-SCA | −channel | +0.90 | 22/24 | 0/24 | 5 |
| AD-SCA | −ring+WTA | +0.11 | 15/24 | 1/24 | 0 |
| AD-SCA | −$K$ adaptation | +0.00 | 1/24 | 0/24 | 6 |

*Table note:* on the AD-PSO side, “−channel” is a single-removal step. Priced instead by the composite step to standard PSO, the median $\Delta$ is unchanged, but a +9.1 spike appears on F3 (D=20) that vanishes under the single removal and is attributed to the endpoint convention rather than the channel. This attribution boundary and the ordering robustness of the pricing are registered as items 5 and 6 of Section V-B.

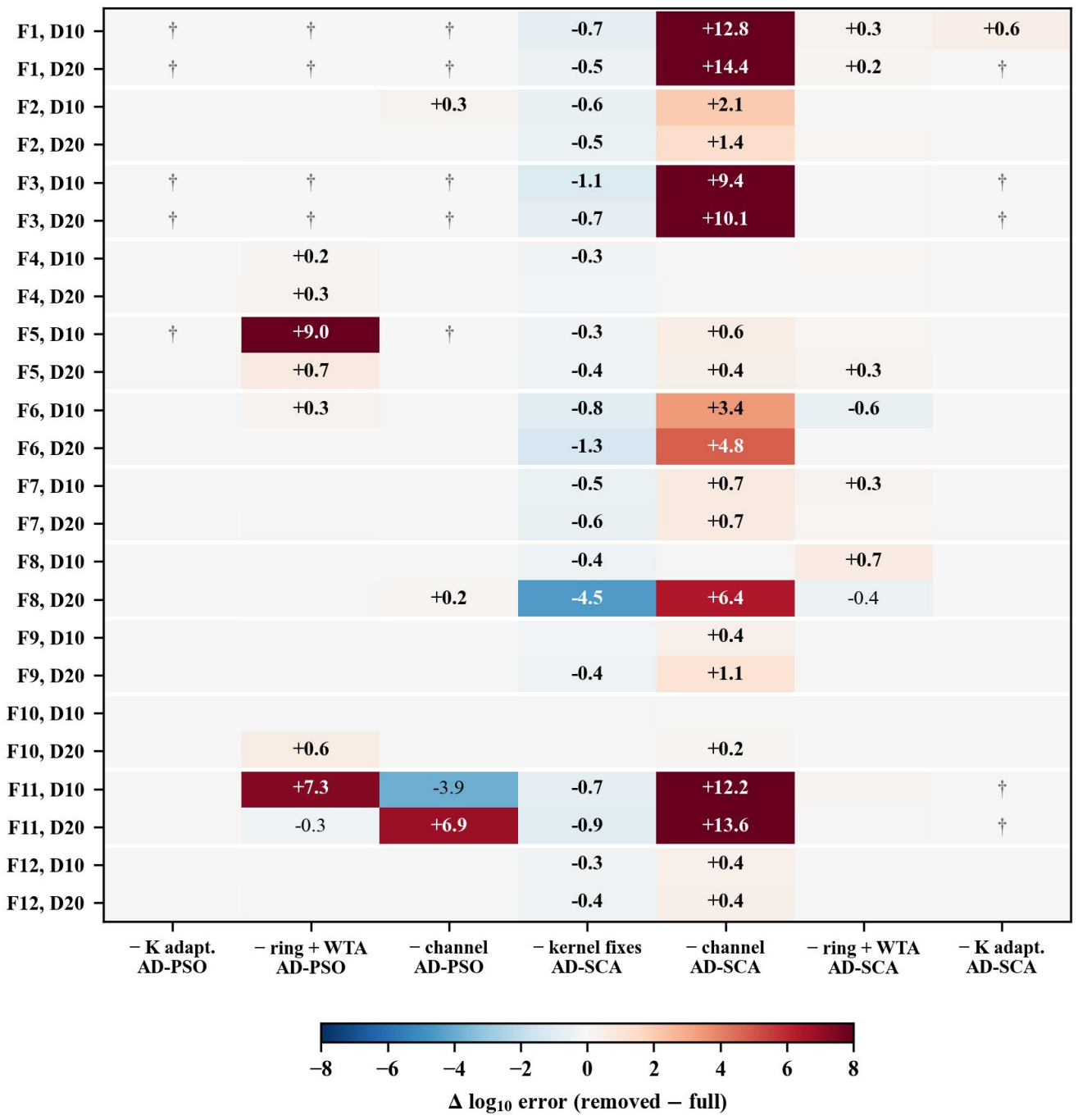

**Fig. 5.** Heatmap of the kernel dependence of channel value (darker colors indicate degradation after mechanism removal).

(1) The two medians differ drastically: after channel removal, the AD-SCA median error rises by 0.90 orders of magnitude, with significant degradation on 22 datasets and no near-zero cell (minimum +0.08), while the AD-PSO median $\Delta$ is +0.002, essentially zero. Under the median view, *Prediction A* is supported with a drastic effect size.

(2) The strong wording is overturned by one cell, F11: it is the only large effect on the AD-PSO side, negative but not significant at D=10 (both sides sit near the $10^{-10}$ floor, so the ratio carries no statistical meaning) and collapsing to +6.9 at D=20; “the inertial side is largely insensitive” cannot stand as written and is registered, per Section V-B, as a partial falsification.

(3) The effect distributions differ in shape: wide on the AD-SCA side (mean +4.02, 14 of 24 cells above +0.5) and sparse on the AD-PSO side (mean +0.14, no cell above +0.5 except F11 (D=20); the only significantly negative cell, F6 (D=20), has $\Delta=-0.04$). Channel value is thus kernel-dependent in distribution shape, universal load-bearing on the oscillatory kernel side and conditional on the inertial kernel side.

Two structural features of Table V stand out. (1) First, the contrast between the two “−channel” rows dominates: one is mostly near-zero, the other a uniform positive band. (2) Second, the pricing of “−ring+WTA” repeats the pattern (+0.01 on 13 of 24 cells vs. +0.11 on 15 of 24 cells), showing that mechanism value is filtered by the kernel dynamics beyond the channel. The adverse entry is the kernel correction on the AD-SCA side ($\Delta=-0.53$, significantly negative on all 24 datasets): it offers no benefit on the bare kernel, yet pays strongly in the presence of the channel and the ring, complementing rather than contradicting Eq. 5. This negative result is registered in Section V-B.

*Prediction A* thus stands: the value of the channel is determined by the kernel that hosts it.

## *C. Test Prediction B: Reversal of the Optimal Scheduling Law*

The second inference of Section III-B reads: a channel that is too fast interrupts the approach of the spiral sink, and one that is too slow leaves the collapsed oscillatory population without escape. In the dose-response experiment, the channel period $T$ is changed from its default 100 to 25, 50, and 200, everything else identical, over all 24 datasets with 30 runs each. The results are shown in Figure 6 ($\Delta$ relative to $T$=100, vertical axis truncated at ±8; dark red dots mark Wilcoxon-significant degradation).

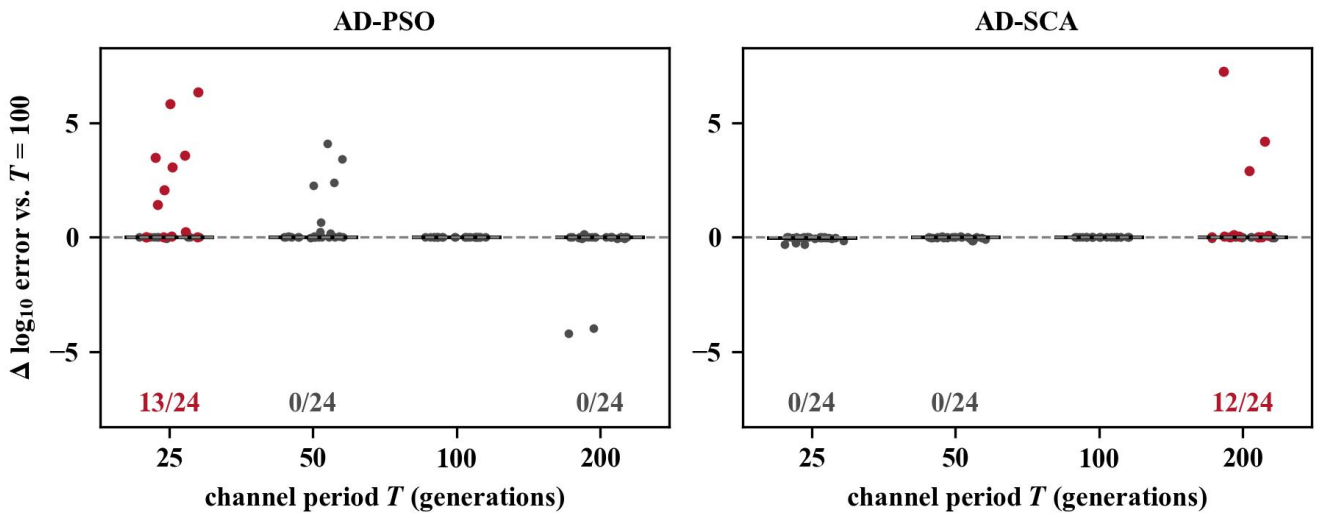

**Fig. 6.** Dose-response of the channel period: short periods harm AD-PSO, and long periods harm AD-SCA.

*Prediction B* is supported in its most conservative form, with a symmetric structure across the three settings. $T$=25 significantly harms AD-PSO (13 of 24 worsened, 7 with large effects), and $T$=50 continues to (12 of 24, 4 with large effects), while AD-SCA is nearly insensitive at these two settings (0/24 and 1/24). $T$=200 significantly harms AD-SCA (12 of 24, including an extreme cell of +7.3), while AD-PSO shows no degradation (0/24, with 7 cells significantly improved). The harmed directions are exactly opposite: each kernel is harmed by the rhythm preferred by the other. The harm concentrates at the two ends of the rhythm spectrum in opposite directions, not as a monotone trend.

The mechanistic reading matches the kernel analysis one-to-one. The spiral sink of AD-PSO rotates about 80° per step, and a channel dwelling 25 generations repeatedly perturbs it before the approach completes, spending the budget on repeated oscillations near the attractor; the recovery term of AD-SCA contracts the population at $1 - c = 0.3$ per generation, and a channel dwelling 200 generations deprives the collapsed population of escape windows through most of the budget. The control-theoretic reading is given in Section V-A.

*Prediction B* thus stands: the optimal rhythm is determined by the kernel order, in opposite directions between the two embodiments. Both predictions of the law have been tested. The last question is whether this neurodynamics vocabulary is mechanism or naming?

## *D. Verification of Predictions 1 to 7: The Mappings Hold*

Instrumented experiments record the per-particle accumulation trajectories, firing event logs, and population states of all 144 runs (72 per embodiment, 12 functions×2 dimensions×3 seeds) under the formal protocol, verifying one by one the seven quantitative predictions of Section III-C. The instrumented data volume (complete per-particle, per-generation trajectories) differs in magnitude from the 30-run benchmark, so 3 seeds cover the full benchmark and the verification is presented as per-run distributions rather than cross-seed means. Figure 7 illustrates the seven predictions with representative instrumented views. In the top row, (a) shows the channel accumulation trajectories of both bodies (AD-PSO on F1, AD-SCA on F10), (b) shows the kick events of both bodies on F10, which drift with the search rather than locking to a global clock, and (c) shows the kick wavefront sweeping along the ring on F11. The bottom row gives the corresponding distributions over all 144 runs, with the numerical summary in Table VI. All seven predictions hold (7/7):

TABLE VI
VERIFICATION FOR THE MAPPING BETWEEN NEURODYNAMICS AND MECHANISMS

| Prediction | AD-PSO measured | AD-SCA measured | Consistent |
| --- | --- | --- | --- |
| 1 | 100 (100-109) | 100 (100-265) | ☑ |
| 2 | [1.008, 1.010] | [1.005, 1.010] | ☑ |
| 3 | 1.14 (0.51-1.72) | 3.11 (0.51-13.1) | ☑ |
| 4 | 2.09 | 12.01 | ☑ |
| 5 | 4 (2-8) | 5 (1-7) | ☑ |
| 6 | median −0.863, all negative | median −0.860, all negative | ☑ |
| 7 | 0/72 | 0/72 | ☑ |

(1) *Dwell time*: the median firing dwell over all 144 runs of both embodiments is exactly 100 generations, matching $T \cdot A_{thresh}$. The right tail of the distribution comes from the post-firing improvement period and does not alter the median structure.

(2) *Kick magnitude:* all firing events (about 450,000 in total) have displacement magnitudes within [1.0, 1.01], matching the theoretical interval.

(3) *Firing rhythm:* the Fano factor of the firing count over a 100-generation window (median 1.14 for AD-PSO, 3.11 for AD-SCA) is $O(1)$ with no power-law tail. Against the reference lines of *Prediction 3* (independent homogeneous firing gives about 1, global synchronization far below 1), the measurements are neither, AD-SCA being obviously above 1, i.e., bursty, which rules out the alarm-clock interpretation. The two embodiments share one channel and one parameter set, yet the rhythm shape is kernel-determined, near-periodic for AD-PSO and bursty, function-dependent for AD-SCA: the kernel dependence at the firing level.

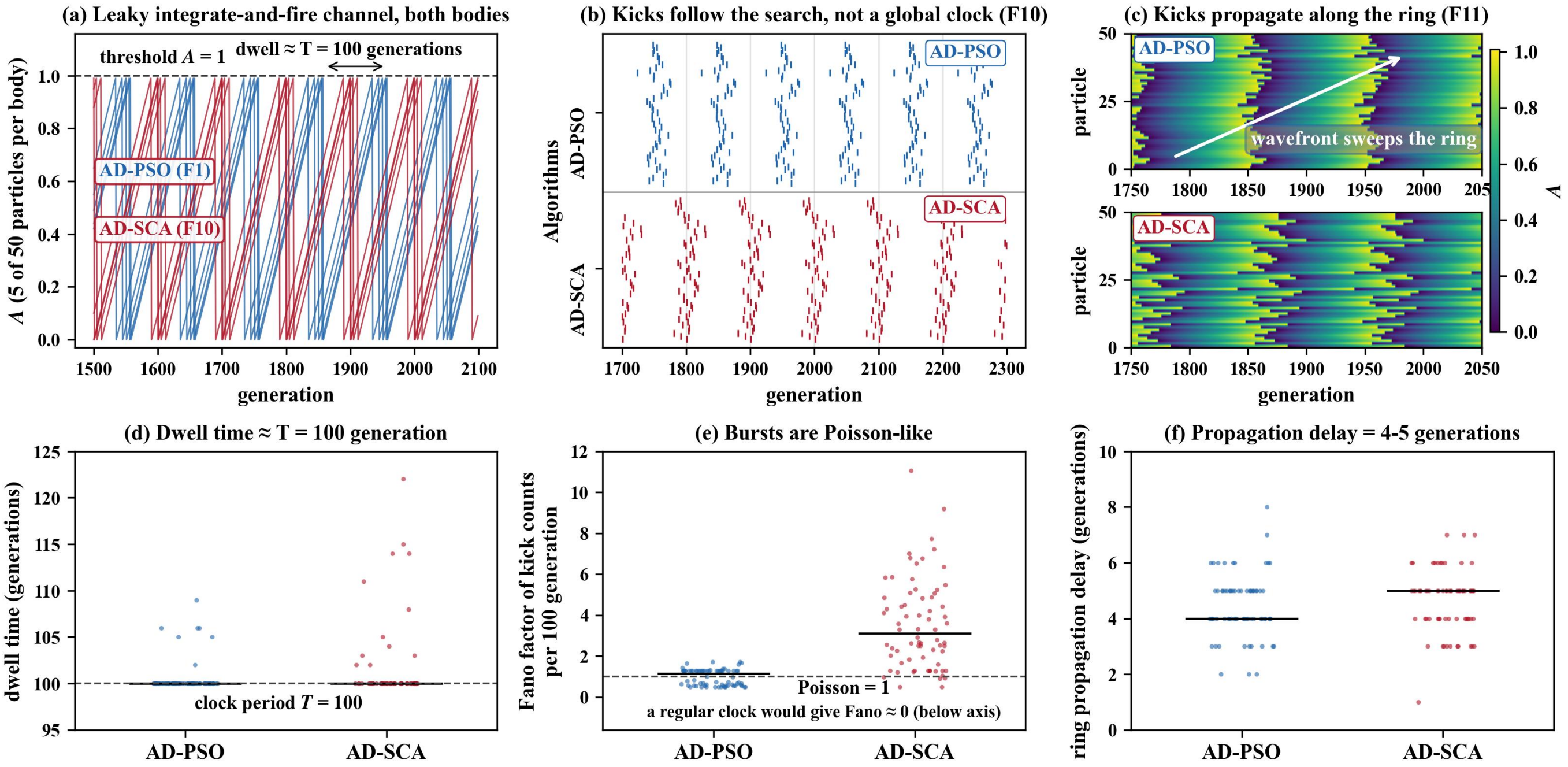

**Fig. 7.** Intuitive forms of the 7 quantitative predictions (the top row), and distributions across all 144 runs (the bottom row).

(4) *Relative scale of escape:* the ratio of kick magnitude to population spread at firing has a median of 2.09 (AD-PSO) and 12.01 (AD-SCA), both far above 1.

(5) Population-level response delay: the median interval until the next firing of the ring neighbors $i \pm 1$ is 4 generations for AD-PSO and 5 for AD-SCA, all 144 runs agreeing in order with $O(\tau_{prop})$; the interface, taking the population-average accumulation as input, responds slower than the single-generation timescale and faster than the dwell period by an order of magnitude.

(6) *Interface coupling direction:* the median correlation between $K$ and $mean(A)$ is −0.86, negative in all 72 runs of each embodiment without exception.

(7) *Structural inactivation:* the amplitude-gain modulation has zero activations in all 144 runs and, per Section III-C, is not counted as an effective component.

Two supplementary remarks follow. (1) First, Figures 7(b) and 7(e) show that the kick-band phases of both embodiments keep drifting and slant across the 100-generation gridline, neither phase-locked to a global clock: the intuitive form of “kicks follow the search rather than an alarm clock”, complementing the Fano-factor criterion of *Prediction 3* from the outside. (2) Second, the propagation delay is read at the robust median level over all 144 runs: 4 to 5 generations matches excitation crossing one neighborhood scale on the ring, the order of $\tau_{prop}$. Extreme values on individual functions are not stated separately.

The final link thus holds: none of the seven quantitative predictions conflicts with the experiments, and every entry of the mapping vocabulary is backed by a falsifiable prediction together with a measured result. The evidence chain of the central law is closed, and the discussion follows in Section V.

# V. DISCUSSION

## *A. Synthesis of the Law and Verification of the Translation*

Taken together, the evidence of Section IV allows a complete statement of the central law: the slow adaptation channel transplants across kernels, and the dynamical order of the kernel determines the distribution shape of its value effect, universal load-bearing on the oscillatory side (a median removal cost of 0.90 orders of magnitude, significant on 22 of 24 datasets, no near-zero cell) and conditional load-bearing on the inertial side (a near-zero median, with a single catastrophic cell of +6.9 on F11 at D=20 amplifying with dimension). The direction of *Prediction A* is supported, while its strong wording is literally overturned by that cell and registered as a partial falsification (Section IV-B). The synthesis here follows the upgraded statement. As for rhythm, the harmed directions are opposite (13/24 vs. 12/24), and *Prediction B* holds in full.

What deserves emphasis is not only the law but the order of its derivation. *Predictions A and B* were proposed in advance from the closed-form kernel analysis of Section III-B, and the experiments test rather than construct: the stability of the inertial kernel comes from the characteristic roots ($|\lambda| = \sqrt{w} < 1$ identically), and the instability of the oscillatory kernel from the mean-square multiplier ($\rho(a) \geq 1$ identically at $c = 0$). A self-stabilizing object calls for restrained intervention, a structurally expansive one for frequent re-injection.

The two arms of the law were written in the algebra of the two kernels before any experimental code existed. The single falsified cell (F11, D=20) marks exactly the boundary of this algebra: the Jury criterion and the mean-square analysis are local linearizations, and the premature capture induced by multi-attractor structure on multimodal and composition landscapes lies beyond their reach, where the channel takes over as escape events, mutually confirmed by *Prediction 4* (kick magnitude/population spread$\gg 1$). This order of analysis first and experiment delimiting is the core advantage of controlled comparison over post-hoc narrative.

Second, the translation is verified end to end. Section III-B declares that the master equation claims only a formal correspondence, an honest starting point but not the end. All 7 quantitative predictions hold (7/7), completing the journey from analogy to tested translation: behind every term, dwell, kick magnitude, Fano factor, relative scale, conduction delay, interface coupling direction, and structural inactivation, there stands a quantitative claim confirmed or refuted by experiment. The criterion of a borrowing shifts from “does it look alike” to “is it right”, and this requirement binds this paper itself, as the overturning of the strong wording of *Prediction A* shows.

Third, the control-theoretic reading organizes the law independently of the neural semantics: the kernel is the plant, the slow channel a controller wrapped around it, and the controller bandwidth should match the plant timescale, the basic common sense of gain scheduling. The law instantiates this sense on two objects of different orders, a first-order one requiring frequent intervention and a second-order one restrained intervention, and it suggests the direction of extrapolation: for kernels of higher or mixed order, the optimal channel rhythm should keep shifting with the object timescale (Section V-D). This reading is a framework at the synthesis stage, not the source of the predictions, which all come from the kernel analysis (Section III-B).

One methodological detail warrants clarification. For multiplicative stochastic processes, typical pathwise decay and mean-square decay can disagree: a single trajectory may appear to contract while the mean square expands. The stability of the oscillatory kernel is therefore judged in mean square (Eq. 5), not from single trajectories, a common pitfall of multiplicative updates recorded here to preclude misuse.

## *B. Negative Results and the Falsification Registry*

The attribution claim depends on the disclosure of all results, including those unfavorable to the simplified narrative. A distinction first: none of the seven quantitative predictions is falsified (7/7 hold); what is falsified are four design- and interpretation-level hypotheses.

(1) First, the amplitude-gain modulation as an effective component (*Prediction 7*, structural inactivation).

(2) Second, the naive reading that channel value equals firing dose: in Figure 8, which plots all 24 datasets with the channel activity (average kicks per generation) on the horizontal axis and the channel value ($\Delta$ of channel removal) on the vertical, the Spearman correlation is −0.28 for AD-PSO (not significant) and −0.41 for AD-SCA (significant at the 0.05 level), with no sign of positive correlation in either and a significant anticorrelation on the AD-SCA side, the more frequently kicked functions bearing the smaller relative cost of channel removal.

(3) Third, the development-stage assumption that the ring topology is a positive edge on any kernel: introduced alone on the SCA side it is a net negative edge (median $\Delta$ is about −4 on the development function F1), turning positive only after the slow channel is connected, in the same direction as the “−ring+WTA” pricing contrast of Part A (+0.01 vs. +0.11).

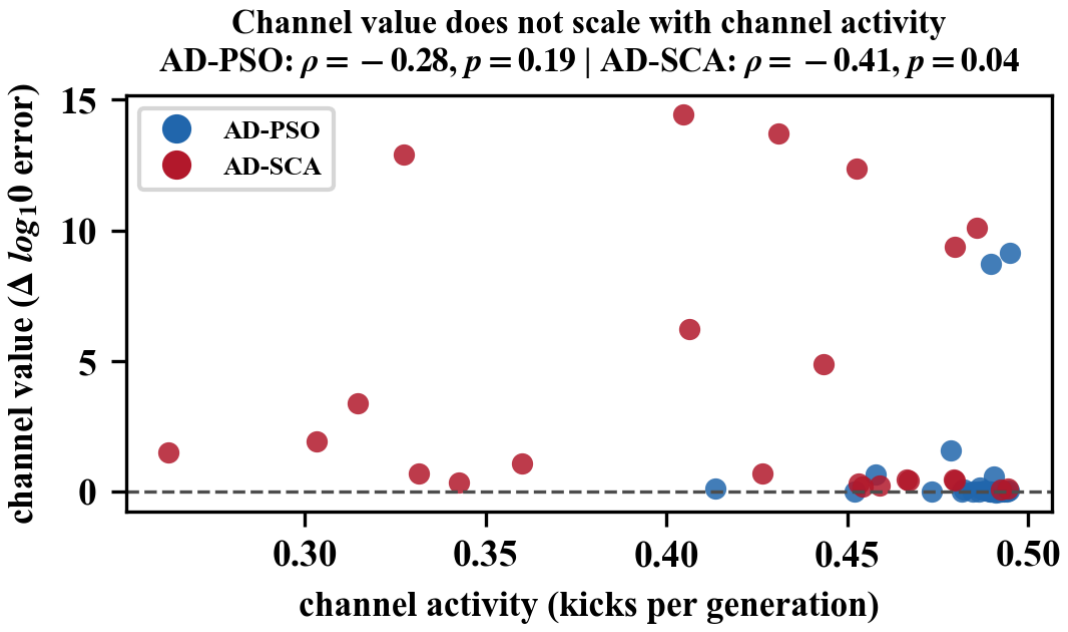

**Fig. 8.** Channel activity vs. value (each point one dataset).

(4) Fourth, the unconditional value of the kernel correction: the recovery term $c = 0.7$, imposed a priori by the kernel analysis to repair the structural divergence of the standard SCA kernel, offers no benefit on the bare kernel, consistent with the community’s silence on kernel-level SCA fixes. Within the full AD-SCA, however, removing it degrades the median error by 0.53 orders of magnitude on all 24 datasets. The correction is therefore registered as conditionally valuable, its worth materializing only in the presence of the channel and the ring.

Two audit observations from the internal review of the ablation protocol are also registered.

(5) Fifth, the attribution boundary of the endpoint convention: the composite step of “removing the channel all the way to standard PSO” shows a spike of +9.1 on F3 (D=20), whereas the clean single removal (reverse-order node) is about zero in the same cell; the spike is attributed to the kernel parameter set and direction-generator convention in the endpoint, not to the channel.

(6) Sixth, the robustness of the removal order: node pairing of the same configuration under different build orders shows no significant difference in any of the 24 pricing cells, so the ablation pricing does not depend on the removal order.

## *C. Design Origin*

The provenance of the pair bears directly on the credibility of the controlled comparison and is disclosed as it is. The development spanned three stages, not preset for comparison. Stage one transplanted the slow adaptation mechanism onto PSO to test whether it alleviates premature convergence, producing AD-PSO. Stage two explored a minimal kernel independently: the velocity memory term was structurally not minimal enough, and the question whether a first-order update could carry the same channel led to a structurally minimal oscillatory algorithm, in hindsight nearly identical in update rule to the well-known SCA [9], which was then developed independently along this route into AD-SCA. Stage three was retrospective: only after both routes matured did we find that the two algorithms share the channel and all peripheral components, the only essential difference being the kernel order, and so happen to constitute a controlled pair.

This order is itself evidence. Had the pair been reverse-assembled for comparison, every shared component could be suspected of serving the results; staged development means each component was introduced before any comparison intent, with its own motivation and test records, its contribution independent of the order of introduction. The origin is therefore not an anecdote but the first support for attribution credibility. Details: https://github.com/BINUCOE/Neurodynamics_Swarm_Optimization.

### *D. Limitations and Extrapolation*

Three limitations are listed. (1) First, the conclusions are confined to single-objective, static, bound-constrained numerical benchmarks; whether the kernel dependence of the channel rhythm persists under constrained, multi-objective, and dynamic environments requires independent testing. (2) Second, the two embodiments are not the only possible pairing: this paper claims minimality and naturalness, leaving extrapolation to other or mixed-order kernels as future work, with the wording of *Predictions A and B* kept portable (the source of stability determines the rhythm of intervention). (3) Third, the Level-B entries of the mapping vocabulary are functional analogies rather than structural isomorphisms, bounded by Table II, and no neural-semantic claim is made beyond it.

Among the unexplained phenomena, the dimension-scaling observation (end of Section IV-A) is the most worth following up: the relative advantage of the oscillatory-kernel-plus-channel combination grows with dimension (the channel load-bearing of the F11 (D=20) cell amplifies likewise), possibly pointing to a more controllable contraction geometry of the first-order kernel in high-dimensional search, which is left as future work.

## VI. CONCLUSION

Starting from a specific mechanism of neurodynamics, this paper translates the leaky integration and threshold reset of SFA into stagnation accumulation and threshold escape in optimization, loads this slow adaptation channel onto the inertial kernel of PSO and the oscillatory kernel of SCA, and thereby constitutes a controlled pair in which the kernel dynamical order is the essential controlled variable. Following the procedure of analysis first and experimental verification, two law-level predictions and seven quantitative predictions are proposed and verified.

The experiments show that the kernel order determines the distribution shape of the channel’s value effect: universal load-bearing on the oscillatory side, conditional load-bearing on the inertial side. The law is not post-hoc fitting but predetermined by the algebra of the two kernels: self-stabilizing objects suit restrained intervention, structurally expansive ones frequent re-injection. One data point (F11, D=20) overturns the strong statement that “the inertial side is largely insensitive” without overturning the law itself; it marks the scope of the kernel analysis, where on multi-attractor landscapes local linearization falls short and premature capture is taken over by the channel’s escape function. Analysis proposes, experiments test and delimit, and discussion revises accordingly, each in its place. This is the research order advocated and followed here.

The methodological contribution runs parallel: a mechanism must have explicit mathematical form, every claim must be falsifiable, variables are isolated by controlled pairs, and negative results and protocol revisions are openly registered, turning borrowing from a rhetorical question into a procedural one. That the strong wording of *Prediction A* is falsified by our own experiments shows the procedure binds the authors as it binds anyone else, which is precisely why it merits the community’s trust. The control-theoretic reading adds that the law holds independently of the neural semantics: the controller bandwidth should match the plant’s timescale. Extension to higher- and mixed-order kernels, and to constrained and multi-objective environments, is left as future work. One neural mechanism can reside in two embodiments, and the dynamical order of the body determines the rhythm at which it breathes.

## REFERENCES

[1] M. S. Shaikh et al., “Applications, classifications, and challenges: A comprehensive evaluation of recently developed metaheuristics for search and analysis,” *Artif. Intell. Rev.*, vol. 58, no. 12, 2025, Art. no. 390.

[2] K. Sörensen, “Metaheuristics—the metaphor exposed,” *Int. Trans. Oper. Res.*, vol. 22, no. 1, pp. 3-18, 2015.

[3] C. L. Camacho-Villalón et al., “Exposing the grey wolf, moth-flame, whale, firefly, bat, and antlion algorithms: Six misleading optimization techniques inspired by bestial metaphors,” *Int. Trans. Oper. Res.*, vol. 30, no. 6, pp. 2945-2971, 2023.

[4] D. Vermetten et al., “Large-scale benchmarking of metaphor-based optimization heuristics,” in *Proc. Genet. Evol. Comput. Conf. (GECCO)*, 2024, pp. 41-49.

[5] F. van den Bergh et al., “A study of particle swarm optimization particle trajectories,” *Inf. Sci.*, vol. 176, no. 8, pp. 937-971, 2006.

[6] J. Benda et al., “A universal model for spike-frequency adaptation,” *Neural Comput.*, vol. 15, no. 11, pp. 2523-2564, 2003.

[7] Y. Mi et al., “Spike frequency adaptation implements anticipative tracking in continuous attractor neural networks,” in *Adv. Neural Inf. Process. Syst.*, vol. 27, 2014, pp. 505-513.

[8] J. Kennedy et al., “Particle swarm optimization,” *Proc. IEEE Int. Conf. Neural Netw. (ICNN)*, vol. 4, 1995, pp. 1942-1948.

[9] S. Mirjalili, “SCA: A sine cosine algorithm for solving optimization problems,” *Knowl.-Based Syst.*, vol. 96, pp. 120-133, 2016.

[10] H. R. Wilson et al., “Excitatory and inhibitory interactions in localized populations of model neurons,” *Biophys. J.*, vol. 12, no. 1, pp. 1-24, 1972.

[11] B. H. Jansen et al., “Electroencephalogram and visual evoked potential generation in a mathematical model of coupled cortical columns,” *Biol. Cybern.*, vol. 73, no. 4, pp. 357-366, 1995.

[12] A. Kumar et al., “Problem definitions and evaluation criteria for the CEC 2022 special session and competition on single objective bound constrained numerical optimization,” Nanyang Technol. Univ., Singapore, Tech. Rep., 2021.

[13] D. Weyland, “A rigorous analysis of the harmony search algorithm: How the research community can be misled by a novel methodology,” *Int. J. Appl. Metaheuristic Comput.*, vol. 1, no. 2, pp. 50-60, 2010.

[14] C. Aranha et al., “Metaphor-based metaheuristics, a call for action: The elephant in the room,” *Swarm Intell.*, vol. 16, no. 1, pp. 1-6, 2022.

[15] M. Clerc et al., “The particle swarm—Explosion, stability, and convergence in a multidimensional complex space,” *IEEE Trans. Evol. Comput.*, vol. 6, no. 1, pp. 58-73, 2002.

[16] I. C. Trelea, “The particle swarm optimization algorithm: Convergence analysis and parameter selection,” *Inf. Process. Lett.*, vol. 85, no. 6, pp. 317–325, Mar. 2003.

[17] V. Kadirkamanathan et al., “Stability analysis of the particle dynamics in particle swarm optimizer,” *IEEE Trans. Evol. Comput.*, vol. 10, no. 3, pp. 245-255, 2006.

[18] J. Kennedy et al., “Population structure and particle swarm performance,” *Proc. Congr. Evol. Comput. (CEC)*, vol. 2, 2002, pp. 1671-1676.

[19] Y. Shi et al., “A modified particle swarm optimizer,” *Proc. IEEE Int. Conf. Evol. Comput. (ICEC)*, 1998, pp. 69-73.

[20] Z.-H. Zhan et al., “Adaptive particle swarm optimization,” *IEEE Trans. Syst., Man, Cybern. B, Cybern.*, vol. 39, no. 6, pp. 1362-1381, 2009.

[21] J. J. Liang et al., “Comprehensive learning particle swarm optimizer for global optimization of multimodal functions,” *IEEE Trans. Evol. Comput.*, vol. 10, no. 3, pp. 281-295, 2006.

[22] Z.-H. Zhan et al., “Orthogonal learning particle swarm optimization,” *IEEE Trans. Evol. Comput.*, vol. 15, no. 6, pp. 832-847, 2011.

[23] L. Abualigah, “Particle swarm optimization: Advances, applications, and experimental insights,” *Comput., Mater. Continua*, vol. 82, no. 2, pp. 1539-1592, 2025.

[24] D. Zhu et al., “Cumulative major advances in particle swarm optimization from 2018 to the present: Variants, analysis and applications,” *Arch. Comput. Methods Eng.*, vol. 32, no. 3, pp. 1571-1595, 2025.

[25] H. Xu et al., “A hybrid differential evolution particle swarm optimization algorithm based on dynamic strategies,” *Sci. Rep.*, vol. 15, no. 1, 2025, Art. no. 4518.

[26] L. Deng et al., “Advancing photovoltaic system design: An enhanced social learning swarm optimizer with guaranteed stability,” *Comput. Ind.*, vol. 164, 2025, Art. no. 104209.

[27] H. Haklı et al., “A novel particle swarm optimization algorithm with Levy flight,” *Appl. Soft Comput.*, vol. 23, pp. 333-345, 2014.

[28] D. Parrott et al., “Locating and tracking multiple dynamic optima by a particle swarm model using speciation,” *IEEE Trans. Evol. Comput.*, vol. 10, no. 4, pp. 440-458, 2006.

[29] A. Gabis et al., “A comprehensive survey of sine cosine algorithm: Variants and applications,” *Artif. Intell. Rev.*, vol. 54, no. 7, pp. 5469-5540, 2021.

[30] J. Liu et al., “Triangular-based sine cosine algorithm for global search and feature selection,” *Sci. Rep.*, vol. 15, no. 1, 2025, Art. no. 12992.

[31] A. Ye et al., “A hybrid algorithm based on improved sine cosine algorithm and population incremental learning and its application to economic load dispatch in power systems,” *AIMS Energy*, vol. 12, no. 6, pp. 1294-1333, 2024.

[32] S. Vigya et al., "A novel chaotic chimp sine cosine algorithm Part-I: For solving optimization problem," Chaos, Solitons & Fractals, vol. 173, Art. no. 113672, 2023.

[33] H.-C. Tsai et al., “True sine cosine algorithm for continuous optimization problems: Bias analysis, potential corrections, and fundamental improvements,” *Appl. Soft Comput.*, vol. 202, 2026, Art. no. 115828.

[34] M. Abd Elaziz et al., “An improved opposition-based sine cosine algorithm for global optimization,” *Expert Syst. Appl.*, vol. 90, pp. 484-500, 2017.

[35] S. Gupta et al., “Improved sine cosine algorithm with crossover scheme for global optimization,” *Knowl.-Based Syst.*, vol. 165, pp. 374-406, 2019.

[36] H. Chen et al., “A multi-strategy enhanced sine cosine algorithm for global optimization and constrained practical engineering problems,” *Appl. Math. Comput.*, vol. 369, 2020, Art. no. 124872.

[37] J. J. Hopfield et al., “Neural computation of decisions in optimization problems,” *Biol. Cybern.*, vol. 52, no. 3, pp. 141-152, 1985.

[38] J. Ji et al., “Neural population dynamics optimization algorithm: A novel brain-inspired meta-heuristic method,” *Knowl.-Based Syst.*, vol. 300, 2024, Art. no. 112194.

[39] S. Wu et al., “Dynamics and computation of continuous attractors,” *Neural Comput.*, vol. 20, no. 4, pp. 994-1025, 2008.

[40] M. Khona et al., “Attractor and integrator networks in the brain,” *Nat. Rev. Neurosci.*, vol. 23, no. 12, pp. 744-766, 2022.

[41] N. Van Thieu, “Opfunu: An open-source Python library for optimization benchmark functions,” *J. Open Res. Softw.*, vol. 12, 2024, Art. no. 8.

[42] J. Derrac et al., “A practical tutorial on the use of nonparametric statistical tests as a methodology for comparing evolutionary and swarm intelligence algorithms,” *Swarm Evol. Comput.*, vol. 1, no. 1, pp. 3-18, 2011.

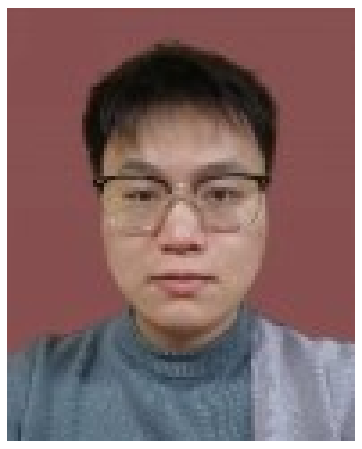

**Xu He**, (*Student Member, IEEE*), is with the School of Instrument Science and Engineering, Southeast University, Nanjing, China (e-mail: hexu@seu.edu.cn). He is pursuing a Ph.D. degree with the School of Instrument Science and Engineering of Southeast University. He has authored 12 JCR Q1/Q1 TOP papers as the first/co-first author. His research interests focus on AI-enabled/brain-inspired PNT. He is a student member of IEEE, CCF, & IOP.

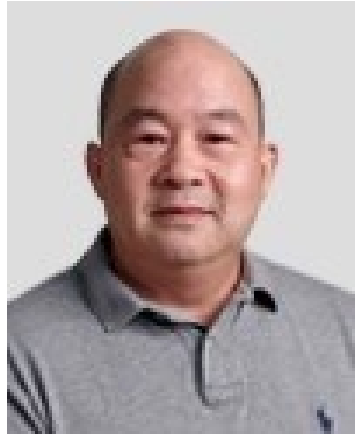

**Xiaolin Meng,** is with the School of Instrument Science and Engineering, Southeast University, Nanjing, China, as Chair Professor of Intelligent Mobility (e-mail: xiaolin_meng@seu.edu.cn). He was a Professor of Intelligent Mobility and a Theme Leader of PNT technologies with the University of Nottingham, Nottingham, U.K., until May 2020. He has authored more than 400 publications and undertaken a research portfolio of more than £20 m. His research interests mainly include intelligent transportation systems and smart cities, CAV, structural health monitoring of large infrastructure, and precision agriculture/livestock farming.

Dr. Meng is the first-ever Professor of Intelligent Mobility in the UK. He is also the director of the China-UK Research Centre of Intelligent Mobility, Southeast University, China; and an Honorary Professor of Imperial College London, UK. He has been selected by the UK’s Research Council as Academic Fellow, and is a Fellow of the RIN and IET, and a Chartered Engineer (CEng) of the UK’s Engineering Council. He is the Executive Editor, Associate Editor, Guest Editor, Editor and Reviewer for over 30 important international journals. His research achievements have been featured in 16 special reports by Science and Technology Daily and BBC. He has served as the chairman of the Institute of Navigation (ION) session and received the ION Best Paper Award and the 2019 UK Engineer “Collaborate to Innovate” Award. He is the founder of the Sino-UK Geospatial Engineering Center and also the founder and chief scientist of UbiPOS UK LTD.

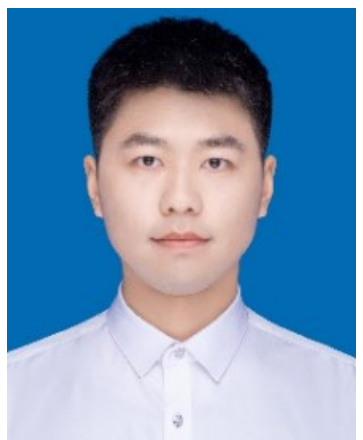

**Youdong Zhang,** (*Student Member, IEEE*), is with the School of Instrument Science and Technology, Southeast University, Nanjing, China (e-mail: ydzhang@seu.edu.cn). He is pursuing a Ph.D. degree with the School of Instrument Science and Engineering of Southeast University. He has authored/co-authored 6 JCR Q1/Q1 TOP papers. His research interests focus on brain-inspired PNT and brain-inspired intelligence.

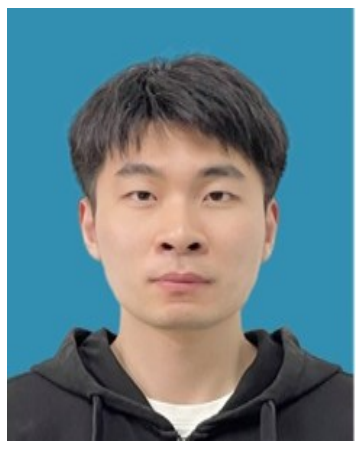

**Wenxuan Yin**, (*Student Member, IEEE*), is with the School of Instrument Science and Engineering, Southeast University, Nanjing, China (e-mail: wenxuan_yin@seu.edu.cn). He is pursuing a Ph.D. degree with the School of Instrument Science and Engineering of Southeast University. He has authored 4 SCI papers. His research interests focus on brain-inspired PNT and intelligent control.

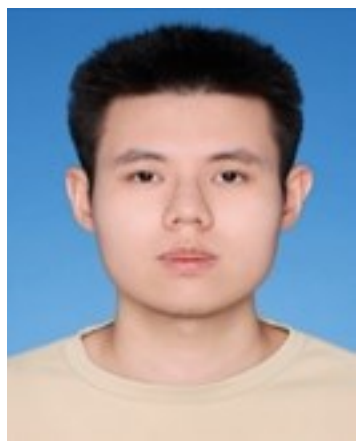

**Fengyuan Liu,** is with the School of Instrument Science and Engineering, Southeast University, Nanjing, China (e-mail: 230268565@seu.edu.cn). He is pursuing a Ph.D. degree with the School of Instrument Science and Engineering of Southeast University. His current research interests include C-V2X collaboration and GNSS PNT.

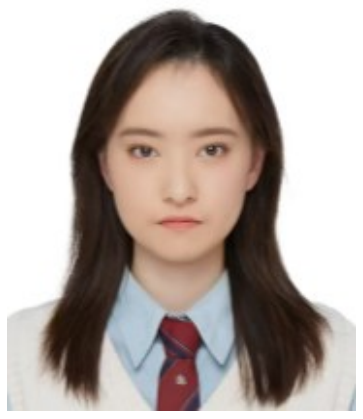

**Yuqing Ma**, is with the School of Instrument Science and Engineering, Southeast University, Nanjing, China (e-mail: yq_Ma@seu.edu.cn). She is pursuing a Ph.D. degree with the School of Instrument Science and Engineering of Southeast University. Her research interests focus on brain-inspired PNT and swarm intelligence.

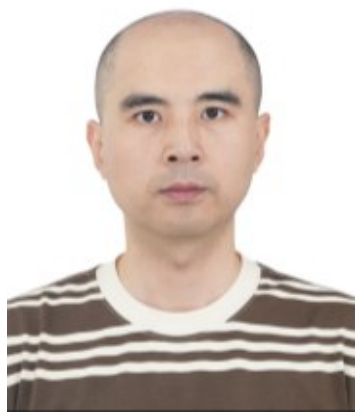

**Xiangdong An**, is with the School of Instrument Science and Engineering, Southeast University, Nanjing, China (e-mail: xiangdong.an@seu.edu.cn). He is currently a Professor with the School of Instrument Science and Engineering, Southeast University, Nanjing, China.

He has authored or coauthored more than 50 research papers. His current research interests include GNSS positioning and attitude determination, multi-source sensor fusion for precise navigation, and AI-enhanced navigation.

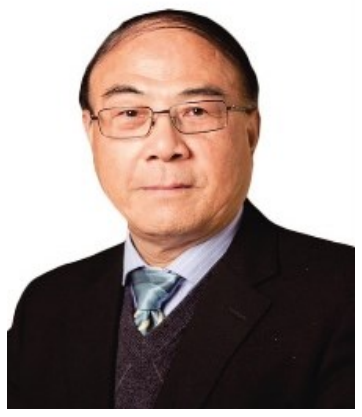

**Jingnan Liu,** is an Academician of the Chinese Academy of Engineering, former president of Wuhan University, the first chancellor of Duke Kunshan University, and director of the National Engineering Research Center for Satellite Positioning System, China (e-mail: jnliu@whu.edu.cn). He has been engaged in the research of geodetic theories and applications, including national coordinate system establishment, GNSS technology, and software development, as well as large project implementation.

Academician Liu is also an Expert in geodesy, surveying engineering and intelligent PNT with a specialty in GNSS technology and applications. As an academic authority in the GNSS and PNT field, he has authored more than 150 publications and has been awarded more than 10 national or provincial prizes for progress in science and technology.